%% file: main.tex
\def\PaperVersion{arxiv}

\def\BlindMode{anonymous}
\def\NamedMode{named}
\def\PreprintMode{arxiv}
\ifx\PaperVersion\BlindMode
  \PassOptionsToClass{anon}{colt2026}
\else
  \ifx\PaperVersion\NamedMode\else
    \ifx\PaperVersion\PreprintMode\else
      \errmessage{Choose named, anonymous or arxiv in main.tex}
    \fi
  \fi
\fi
\let\OriginalBibStyle\bibliographystyle
\def\bibliographystyle#1{\OriginalBibStyle{linkedplainnat}}
\documentclass{colt2026}
\let\bibliographystyle\OriginalBibStyle

\usepackage{times}
\usepackage{amsmath,amssymb}
\hypersetup{hidelinks,bookmarksnumbered,
  pdftitle={A Square Law for Directional Curvature in Deep Linear Networks}}
\title[Directional Curvature in Deep Linear Networks]{
A Square Law for Directional Curvature in Deep Linear Networks}

\jmlrvolume{}
\jmlrpages{}
\ifx\PaperVersion\BlindMode
  \jmlryear{}
  \jmlrproceedings{COLT}{Anonymous manuscript}
  \jmlrworkshop{COLT 2027}
  \editor{}
  \jmlrauthors{Anonymous authors}
  \coltauthor{}
\else
  \ifx\PaperVersion\PreprintMode
    \jmlryear{2026}
    \jmlrproceedings{Preprint}{Preprint}
    \jmlrworkshop{}
  \else
    \jmlryear{2026}
    \jmlrproceedings{Draft}{Author draft}
    \jmlrworkshop{COLT 2027}
  \fi
  \input{authors}
\fi

\begin{document}
\maketitle

\input{abstract}
\input{introduction}
\input{results}
\input{related}
\input{proof}
\input{experiments}
\input{discussion}

\input{disclosure}
\bibliography{references}

\appendix
\input{appendix-proofs}
\input{appendix-experiments}
\end{document}

%% file: authors.tex
\hypersetup{pdfauthor={Yiheng Zhang, Jiayu Chen, Leong Hou U}}
\author{%
  \Name{Yiheng Zhang} \Email{yiheng.zhang@connect.um.edu.mo}\\
  \addr University of Macau
  \AND
  \Name{Jiayu Chen} \Email{jiayuc@hku.hk}\\
  \addr The University of Hong Kong
  \AND
  \Name{Leong Hou U}$^{*}$ \Email{ryanlhu@um.edu.mo}\\
  \addr University of Macau\\[4pt]
  {\normalfont\footnotesize $^{*}$Corresponding author}
}

%% file: abstract.tex
\begin{abstract}
Optimizers such as Muon and Adam are widely used to train deep neural
networks, yet their update geometry is often studied one matrix at a
time. In a deep network, first-order descent adds across layers,
but curvature couples every pair. Can the same
feature of an update predict both? We compare gradient, entrywise
sign and polar updates of equal length in each layer of a deep
linear network under squared loss. For each rule we compute a
coefficient $q$ from the projection of the update onto the leading
gradient mode. In a joint limit of depth and width, we prove that
with high probability at Gaussian initialization, first-order descent
relative to the gradient is asymptotic to $q$ and relative curvature
to $q^2$. In particular, the gradient-to-polar curvature ratio is
asymptotic to the network width. The dominant interactions each
multiply two projections, one from each layer. Their common sign
preserves the square law when we sum over all pairs.
\end{abstract}


%% file: introduction.tex
\section{Introduction}\label{sec:intro}

When a layer gradient is nearly rank one, a gradient step puts
almost all its squared length into a single singular direction.
A polar step of the same Frobenius length weights all $d$ singular
directions equally. Taking signs instead gives all nonzero entries
equal magnitude. These last two rules idealize orthogonalization
in Muon \citep{jordan2024muon} and coordinatewise normalization
in Adam \citep{kingma2015adam,balles2018dissecting}.

In this example most of the polar step is orthogonal to the
gradient at large width. That part contributes nothing to
first-order descent. In a deep network, however, it can interact
with updates at other layers and change the curvature of the step.
Which components matter when all layers move together?

To isolate the effect of composing layers, we study deep linear
networks. In least squares with isotropic inputs, fitting a $d\times d$
matrix directly gives the same curvature in every unit direction.
Writing it as a product of $L$ square matrices preserves the class of
linear maps but introduces a mixed derivative for every pair of layers.
Even as the number of pairs grows quadratically, the products between
layers can contract enough to make the entire Hessian small at
initialization \citep{orvieto2022vanishing}.

We find that the relative curvatures on this shrinking scale depend
on a single projection. At Gaussian initialization, let $q$ denote
the asymptotic magnitude of a unit update's projection onto the
leading gradient mode in an interior layer. We prove that as depth
and width grow together in a suitable range, polar retains a fraction
$q=1/\sqrt d$ of the gradient's first-order descent and $q^2=1/d$
of its curvature, to leading order. The same law holds for sign
with $q=2/\pi$.

\paragraph{What reaches the output?}
Freeze all but one interior layer and suppose the products on either
side have rank one. In suitable bases only one entry of the update
affects the output. The layer gradient, if nonzero, points along this
coordinate. The linear decrease is proportional to that entry and
the curvature to its square. A unit gradient step puts its entire
length there, whereas a unit polar step has projection $1/\sqrt d$.

In the original coordinates the gradient is an outer product.
Taking signs replaces each vector by its sign pattern. For a
uniform random unit vector, the cosine between the two approaches
$\sqrt{2/\pi}$. The product of the two cosines gives the sign
projection (Section~\ref{sec:projection}).

\paragraph{Why the full network is harder.}
When two layers move, the output itself has a quadratic term.
Squaring the error pairs it with the residual. In our depth regime
these interactions dominate the squared first variation that explained
the one-layer example. Now the two factors of $q$ must come from
\emph{different} layers. Even if each pair contributes the right
factors, cancellation among signed terms could erase the comparison.

Each pair splits the \emph{same} end-to-end matrix into three segments.
For well-separated interior layers, the outer segments select the
leading input and output directions of the full product. At each end
of the middle segment we compare its leading direction with the one
selected when that layer moves alone. With the outer directions
aligned, we show that the two inner products have positive product.
A common residual projection then sets the sign of the leading terms,
whose sum dominates the remaining pairs.

%% file: results.tex
\section{Descent and curvature of a simultaneous update}\label{sec:results}\label{sec:setup}

Let $W=(W_1,\ldots,W_L)$ and let $W^*$ be a linear teacher, with all
matrices in $\mathbb R^{d\times d}$. For inputs with identity second
moment, the mean squared error per output coordinate is
\begin{equation}\label{eq:chain}
 \mathcal L(W)=\frac1d\|R\|_F^2,\qquad
 R=P-W^*,\qquad P=W_L\cdots W_1 .
\end{equation}
Write $G_i=\nabla_{W_i}\mathcal L$. For any direction
$u=(u_1,\ldots,u_L)$ fixed at $W$, we have
\begin{equation}\label{eq:q1def}
 \mathcal L(W-su)-\mathcal L(W)
 =-sQ_1(u)+s^2\mathrm Q_2(u)+O(s^3),\qquad
 Q_1(u)=\sum_i\langle G_i,u_i\rangle_F .
\end{equation}
The cross terms we seek are in the off-diagonal blocks of the Hessian
in $\mathrm Q_2(u)=\tfrac12\langle u,\nabla^2\mathcal L(W)u\rangle$.
For $L=1$ there are no such blocks and \eqref{eq:chain} gives
$\mathrm Q_2(u)=1/d$ for every unit direction. For a deep chain,
Table~\ref{tab:arms} compares the two coefficients at the same
initialization, using polar as the reference for both.

\begin{table}[!ht]
\centering
\caption{Projection coefficients and asymptotic ratios at initialization
(Theorem~\ref{thm:fulltax} and Corollary~\ref{cor:invariant}).}
\label{tab:arms}
\begin{tabular}{@{}lcccc@{}}
\hline
Rule $\mathfrak o$ & Update $u_i^{\mathfrak o}$ & $q(\mathfrak o)$
 & $Q_1(\mathfrak o)/Q_1(M)$ & $\mathrm Q_2(\mathfrak o)/\mathrm Q_2(M)$\\
\hline
Gradient ($G$) & $G_i/\|G_i\|_F$ & $1$ & $\sqrt d$ & $d$\\
Sign ($A$) & $\operatorname{sign}(G_i)/d$ & $2/\pi$ & $2\sqrt d/\pi$ & $4d/\pi^2$\\
Polar ($M$) & $\mathrm{polar}(G_i)/\sqrt d$ & $1/\sqrt d$ & $1$ & $1$\\
\hline
\end{tabular}
\end{table}

We write $Q_k(\mathfrak o)=Q_k(u^{\mathfrak o})$. For a full SVD
$H=U\Sigma V^\top$ we take $\mathrm{polar}(H)=UV^\top$, fixing any
orthogonal completion if $H$ is singular. With $\operatorname{sign}(0)=0$,
a gradient block with $m$ nonzero entries gives $\|u_i^A\|_F=\sqrt m/d$.
At Gaussian initialization $m=d^2$ almost surely, so each rule moves
each layer a distance $s$. The values of $q$ depend only on the
rule and the width. Section~\ref{sec:projection} derives them from
the geometry of a single layer.

\paragraph{The full form at initialization.}
We initialize all entries independently with Gaussian fan-in scaling. As $d\to\infty$, take

\begin{equation}\label{eq:kaiming}
 (W_i)_{ab}\sim\mathcal N(0,1/d),\qquad
 d^{11/5}\lesssim L,\qquad L/d^{5/2}\longrightarrow0 .
\end{equation}
The deterministic teacher may have any rank and orientation subject to
\begin{equation}\label{eq:teacher}
 \|W^*\|_F\ge e^{-L/(20d)} .
\end{equation}
This allows even polynomially small teachers. The lower bound ensures
that, with high probability, the teacher dominates the contracting
product $P$ in the residual projection that sets the curvature sign.

\begin{theorem}[The full second-order form]\phantomsection\label{thm:fulltax}
Assume \eqref{eq:kaiming} and \eqref{eq:teacher}. With probability
$1-o(1)$ all three coefficients are nonzero and the following holds
for every $\mathfrak o,\mathfrak o'\in\{G,A,M\}$.

\begin{equation}\label{eq:fullmain}
 \frac{\mathrm Q_2(\mathfrak o)}{\mathrm Q_2(\mathfrak o')}
 =\frac{q(\mathfrak o)^2}{q(\mathfrak o')^2}\big(1+o(1)\big).
\end{equation}
\end{theorem}

On the same draw, $\mathrm Q_2(G)/\mathrm Q_2(M)\sim d$ and
$\mathrm Q_2(A)/\mathrm Q_2(G)\to4/\pi^2$ in probability.
The ratios are predictable even though the common sign is random.
All three curvatures are positive or all three are negative,
each with limiting probability $1/2$ (Section~\ref{sec:sign}). In the first case
polar loses less of its linear decrease to the quadratic correction.
In the second, the gradient gains more from it.

\paragraph{Matching first-order descent.}
At equal step length the gradient also gives a larger linear decrease
than polar. Does the gap in the quadratic correction persist if we match this decrease?
For $Q_1(u)>0$, a step of length $\Delta/Q_1(u)$ gives a linear
decrease of $\Delta$ and a quadratic correction $\Delta^2 K(u)$,
where $K(u)=\mathrm Q_2(u)/Q_1(u)^2$. Write $K(\mathfrak o)=K(u^{\mathfrak o})$.

\begin{corollary}[First- and second-order scaling]\phantomsection\label{cor:invariant}
Under the assumptions of Theorem~\ref{thm:fulltax}, with probability $1-o(1)$,
\eqref{eq:fullmain} holds and a single $\Lambda_1>0$ satisfies
\begin{equation}\label{eq:q1scale}
 Q_1(\mathfrak o)=q(\mathfrak o)\Lambda_1\big(1+o(1)\big).
\end{equation}
Consequently, for every pair of rules,
\begin{equation}\label{eq:qq2inv}
 \frac{K(\mathfrak o)}{K(\mathfrak o')}=
 \frac{\mathrm Q_2(\mathfrak o)/Q_1(\mathfrak o)^2}
      {\mathrm Q_2(\mathfrak o')/Q_1(\mathfrak o')^2}=1+o(1).
\end{equation}
\end{corollary}

Matching first-order descent fixes only the component along the
gradient. Here it also fixes the leading quadratic correction,
since the two leading terms depend on the step through
$s q(\mathfrak o)$ and its square. At fixed $W,d,L$ we have
\begin{equation}\label{eq:matched}
 \mathcal L\!\left(W-\frac{\Delta}{Q_1(u)}u\right)-\mathcal L(W)
 =-\Delta+\Delta^2 K(u)+O(\Delta^3),\qquad
 \Delta\to0 .
\end{equation}
Matching $\Delta$ exactly to first order requires measuring $Q_1$.
For the leading terms alone, \eqref{eq:q1scale} lets us use the
constants in Table~\ref{tab:arms}. A polar step of length $s$ corresponds
to $s/\sqrt d$ for the gradient and $\pi s/(2\sqrt d)$ for sign.
Section~\ref{sec:empirical} tests how well this prescription predicts
the loss decrease from one finite step at trained weights.

%% file: related.tex
\section{Related work}\label{sec:related}

\paragraph{The geometry of a matrix update.}
Each of the three updates maximizes linear decrease under a different
constraint. A Frobenius norm ball gives the normalized gradient,
a spectral norm ball gives a polar factor, and an entrywise bound
gives the sign matrix \citep{bernstein2024old,bernstein2025modular}.
To compare the progress these directions allow,
\citet{shulgin2026quadratic} study line search
on matrix quadratics. For positive curvature the optimal decrease is
$1/(4K(u))$ in our notation.

\paragraph{Learning a factored map.}
Factoring a linear map changes learning dynamics
\citep{saxe2014exact,arora2018optimization,bordelon2025deep}
and implicit bias \citep{arora2019implicit,gidel2019implicit}.
In a two-layer linear network, \citet{dragutinovic2026bias} show
that spectral gradient flow, an idealization of Muon, can learn
several singular modes simultaneously. Even for a single step,
factoring the map changes the comparison between directions:
the curvature in $K(u)$ now includes interactions between layers.

\paragraph{Curvature across layers.}
How much of this coefficient can individual layers explain?
In language models, \citet{wang2026curvature} find that within-layer
terms account for much of the difference in directional sharpness
later in training. At initialization, one way to study the geometry
of a single matrix block is through the expected outer product of
its gradient \citep{deng2026structure}. In our depth regime the
dominant contributions at initialization come from \emph{pairs}
of layers. The curvature on a given draw depends on how the
signed contributions of these pairs add up.

\paragraph{Depth and random products.}
Different pairs involve overlapping segments of the same chain.
The Lyapunov spectrum of Gaussian products
\citep{oseledets1968multiplicative,newman1986distribution}
and finite-length estimates \citep{hanin2021products} describe how a
single segment contracts. At large depths the entire Hessian can
become small \citep{orvieto2022vanishing}. To determine which
terms reinforce one another on this shrinking scale, we relate
the singular vectors of these segments.

%% file: proof.tex
\section{How depth shapes the second-order form}\label{sec:outline}

To see where two updates meet, first expand the network output.
Let $\mathrm{pre}_i=W_L\cdots W_{i+1}$ and
$\mathrm{post}_i=W_{i-1}\cdots W_1$, with empty products equal to the
identity. Replacing $W_i$ by $u_i$ gives the first variation
$F_i=\mathrm{pre}_i u_i\mathrm{post}_i$. Replacing two factors at $i<j$ gives
\[
 F_{ij}=\mathrm{pre}_j u_j M_{ij} u_i\mathrm{post}_i,\qquad
 M_{ij}=W_{j-1}\cdots W_{i+1}.
\]
The coefficients of $s$ and $s^2$ in $P(W-su)$ are $-\sum_i F_i$
and $\sum_{i<j}F_{ij}$. Squaring the residual in \eqref{eq:chain} gives
\begin{equation}\label{eq:tax}
 \mathrm Q_2(u)=
 \underbrace{\frac1d\Big\|\sum_i F_i\Big\|_F^2}_{\text{Gauss--Newton}}
 +\underbrace{\frac2d\sum_{i<j}\langle R,F_{ij}\rangle_F}_{\text{residual}} .
\end{equation}
With only one moving layer the residual term vanishes. We can then
read both coefficients from $F_i$ alone. The question for a joint
step is how the component of $u_i$ selected by $F_i$ enters $F_{ij}$.

\subsection{What a layer transmits}\label{sec:projection}

Let $(\sigma_1^i,a_1^i,b_1^i)$ and $(\tau_1^i,c_1^i,d_1^i)$ be the
leading singular triples of $\mathrm{pre}_i$ and $\mathrm{post}_i$,
respectively, with the left singular vector listed first. For a moment
suppose both products have rank one. Suppressing the index $i$ on
the singular vectors and values, we obtain
\begin{equation}\label{eq:outline}
 F_i=\sigma_1\tau_1\,a_1(b_1^\top u_i c_1)d_1^\top,\qquad
 G_i=\frac{2}{d}\sigma_1\tau_1(a_1^\top R d_1)b_1 c_1^\top .
\end{equation}
The first-order contribution $\langle G_i,u_i\rangle_F$ is proportional
to $b_1^\top u_i c_1$, and the single-layer curvature is
$\|F_i\|_F^2/d=(\sigma_1\tau_1)^2|b_1^\top u_i c_1|^2/d$.
For $a_1^\top R d_1\ne0$, write
$\varsigma=\operatorname{sign}(a_1^\top R d_1)$. Then
\[
 b_1^\top u_i^G c_1=\varsigma,\qquad
 b_1^\top u_i^A c_1=\varsigma\,\frac{\|b_1\|_1\|c_1\|_1}{d},\qquad
 b_1^\top u_i^M c_1=\frac{\varsigma}{\sqrt d}.
\]
The polar identity holds for every orthogonal completion. For sign,
each $\ell_1$ norm concentrates around $\sqrt{2d/\pi}$ for uniform
directions on the sphere \citep{ledoux2001concentration}. This gives
the three projection magnitudes $q$ in Table~\ref{tab:arms}. To use
them in a Gaussian chain, we need to know when the rank-one calculation
is accurate.

\paragraph{Spectral concentration in long products.}
Let $B$ be a product of $\ell$ consecutive layers.
Lemma~\ref{lem:sgap} gives the relative tail bound
\begin{equation}\label{eq:o2}
 \sum_{k\ge2}\frac{\sigma_k(B)^2}{\sigma_1(B)^2}
 \le\frac{\|\Lambda^2 B\|_F^2}{\sigma_1(B)^4}
 \le e^{-\ell/(4d)}
\end{equation}
except on an event of probability at most $2d^2e^{-\ell/(300d)}$.
Why does area enter a rank-one approximation? The largest area
stretch is $\sigma_1(B)\sigma_2(B)$, so a second substantial singular
value would preserve area relative to squared length. In one Gaussian
layer the squared length of a unit vector has law $X\sim\chi_d^2/d$.
The squared area for an orthonormal pair has law $XY$, where
$Y\sim\chi_{d-1}^2/d$ is independent of $X$. The lost dimension comes
from projecting the second image off the first. Appendix~\ref{sec:appendix-c}
uses fractional moments to accumulate this difference over layers.

Under \eqref{eq:kaiming}, a union bound gives \eqref{eq:o2} for
all segments of length at least $\sqrt L-1$ with high probability.
This covers both sides of every interior layer
$\sqrt L\le i\le L-\sqrt L$.

\paragraph{Stability of the projections.}
A small spectral tail can still matter if the residual nearly misses
the leading mode. Put $\bar G_i=dG_i/2=\mathrm{pre}_i^\top R\,\mathrm{post}_i^\top$
and $\bar g_{11}^i=(b_1^i)^\top\bar G_i c_1^i$. The residual lower bound
in Section~\ref{sec:sign} turns \eqref{eq:o2} into a relative estimate
uniform over these layers,
\[
 \bar G_i=\bar g_{11}^i b_1^i(c_1^i)^\top+T_i,\qquad
 \|T_i\|_F\le e^{-c d^{1/10}}|\bar g_{11}^i|
 \qquad\text{(Proposition~\ref{prop:c1} and Lemma~\ref{lem:gamma}).}
\]
Does this approximation survive the update rule? Taking signs can
flip many entries, but at each flip the rank-one entry is no larger
in magnitude than the perturbation. Summing with the projection
weights controls their total effect. For the polar factor, the smaller
singular vectors can rotate freely. Wedin's theorem
\citep{wedin1972perturbation} controls the leading pair, and
orthogonality limits the others' contribution to the projection.
Appendix~\ref{sec:appendix-b} also bounds the error when one test
vector changes, as happens in the mixed term.

\subsection{Factoring the interactions}\label{sec:factor}

For a pair of interior layers, the same estimate covers the
middle product in $F_{ij}$ if the layers are far enough apart.
The Gauss--Newton term uses only the $F_i$ and needs no such
separation. We call the following ranges the band:
\begin{equation}\label{eq:sets}
 \mathcal I=[\sqrt L,L-\sqrt L]\cap\mathbb Z,\quad
 \mathcal S_{GN}=\mathcal I^2,\quad
 \mathcal S_{RES}=\{\{i,j\}\subset\mathcal I:|i-j|\ge\sqrt L\}.
\end{equation}
The corresponding restriction of \eqref{eq:tax} is
\begin{equation}\label{eq:taxs}
 \mathrm Q_{2,\mathcal S}(u)=\frac1d\Big\|\sum_{i\in\mathcal I}F_i\Big\|_F^2
 +\frac2d\sum_{\{i,j\}\in\mathcal S_{RES}}\langle R,F_{ij}\rangle_F .
\end{equation}
Each residual pair is counted once, with $i<j$, while the
Gauss--Newton sum keeps its diagonal.

Take an in-band pair $i<j$ and let $(\mu_1,f_1,h_1)$ be the
leading singular triple of $M_{ij}$. Follow the input through
$F_{ij}$, keeping only the leading mode of each product.
Suppressing scalar factors, the directions are
\[
 d_1^i \xrightarrow{\mathrm{post}_i} c_1^i
 \xrightarrow{u_i} u_i c_1^i
 \xrightarrow{M_{ij}} f_1
 \xrightarrow{u_j} u_j f_1
 \xrightarrow{\mathrm{pre}_j} a_1^j .
\]
The middle product projects $u_i c_1^i$ onto $h_1$, and the last
projects $u_j f_1$ onto $b_1^j$. The resulting contribution to
$t_{ij}^{\mathrm{RES}}=\langle R,F_{ij}\rangle_F/d$ is
\[
 \frac{\sigma_1^j\mu_1\tau_1^i}{d}
 ((a_1^j)^\top R d_1^i)
 \big((b_1^j)^\top u_j f_1\big)
 \big(h_1^\top u_i c_1^i\big).
\]
For a step at $i$ alone, the whole product above $i$ selects the
direction $b_1^i$. Once we also update $j$, the first product the
step encounters ends just below $j$. Its input direction is $h_1$.
Similarly $f_1$ replaces $c_1^j$ at layer $j$. Thus the two scalars
we need are projections of the updates against different test directions.

Assume $\bar g_{11}^i\ne0$ on $\mathcal I$ and put
$\varsigma_i=\operatorname{sign}(\bar g_{11}^i)$. For rules
$\mathfrak o_1$ at $i$ and $\mathfrak o_2$ at $j$, write
\[
\begin{aligned}
 h_1^\top u_i c_1^i &= q(\mathfrak o_1)\varsigma_i\, h_1^\top b_1^i + e_i,\\
 (b_1^j)^\top u_j f_1 &= q(\mathfrak o_2)\varsigma_j\, (c_1^j)^\top f_1 + e_j .
\end{aligned}
\]
Each line retains one original test direction. The projection
estimates of Appendix~\ref{sec:appendix-b} therefore control $e_i$
and $e_j$ even for polar, where the part of the update outside its
leading mode can have Frobenius norm close to one. Removing the
two $q$ factors from the leading contribution leaves
\begin{equation}\label{eq:o1}
 W^{\mathrm{RES}}_{ij}
 =\frac{\sigma_1^j\mu_1\tau_1^i}{d}\,
 ((a_1^j)^\top R d_1^i)\,\varsigma_j\varsigma_i\,
 \underbrace{((c_1^j)^\top f_1)(h_1^\top b_1^i)}_{\text{middle overlaps}} .
\end{equation}

The Gauss--Newton summand $t_{ij}^{\mathrm{GN}}=\langle F_i,F_j\rangle_F/d$
likewise contains one projection from each factor. Collecting the
discarded modes and projection errors in either summand gives the
exact identity (Lemma~\ref{lem:pairing})
\begin{equation}\label{eq:pairmain}
 t_{ij}=q(\mathfrak o_1)q(\mathfrak o_2)
 \big(W_{ij}+\delta_{ij}(\mathfrak o_1,\mathfrak o_2)\big).
\end{equation}
For a common rule, summing with the multiplicities in \eqref{eq:taxs} gives
\begin{equation}\label{eq:f1}
 \mathrm Q_{2,\mathcal S}(\mathfrak o)
 =q(\mathfrak o)^2\big(Q_W+Q_\delta(\mathfrak o,\mathfrak o)\big).
\end{equation}
Only the signed remainder $Q_\delta$ inside the parentheses depends
on the rule. The square law follows if $|Q_\delta|/|Q_W|\to0$.
Even small errors per pair could spoil this comparison if the leading
weights cancelled.

\subsection{A common sign for the leading residual terms}\label{sec:sign}

In \eqref{eq:o1} cancellation could come from the residual projections
or from the middle overlaps. Both depend on the pair. We compare them
in a common choice of coordinates.

\paragraph{The residual projection.}
Every pair of layers gives a factorization of the same matrix $P$.
Let $(a^*,d^*)$ be a leading singular pair with
$(a^*)^\top P d^*=\sigma_1(P)$, and put
\begin{equation}\label{eq:zstar}
 z^*=(a^*)^\top R d^*=\sigma_1(P)-(a^*)^\top W^*d^* .
\end{equation}
Orient the local singular pairs so that $a_1^i$ and $d_1^i$ have
positive inner products with $a^*$ and $d^*$, respectively. Projecting
$Pd^*$ orthogonally to $a_1^i$ kills the leading mode of
$\mathrm{pre}_i$. Testing $P$ against $a_1^i,d_1^i$ bounds its norm
from below. Together these give
\begin{equation}\label{eq:o5}
 \sin\angle(a^*,a_1^i)
 \le \frac{\sigma_2^i}{\sigma_1^i}
 \frac{\|W_i\|_{\mathrm{op}}}{|(b_1^i)^\top W_i c_1^i|}.
\end{equation}
Before orientation the local frames are independent of $W_i$, so
the coupling has law $\mathcal N(0,1/d)$. Orientation preserves its
magnitude. With high probability the second factor in \eqref{eq:o5}
is at most polynomial in $d$ for all layers, while the first decays
faster than any inverse polynomial in the interior. The same argument
applies to $d_1^i$.

Alignment gives an absolute error in the residual projection. To
control its sign we need the projection itself to be larger than
this error. Lemma~\ref{lem:gevents} gives, with high probability,
\[
 \sigma_1(P)\le e^{-L/(10d)},\qquad
 |(a^*)^\top W^*d^*|\ge\frac{\|W^*\|_F}{d\log^2d}.
\]
By \eqref{eq:teacher} the teacher projection dominates in \eqref{eq:zstar}.
Combining these bounds with alignment yields
$(a_1^j)^\top R d_1^i=z^*(1+o(1))$ for all $i,j\in\mathcal I$.
In particular $\varsigma_i=\operatorname{sign}(\bar g_{11}^i)$ equals
$\operatorname{sign}(z^*)$ throughout the interior.

\paragraph{The middle directions.}
Since $\varsigma_j\varsigma_i=1$, only the middle overlaps could
reverse the sign of $z^*$. Both have magnitude close to one
(Lemma~\ref{lem:galign}). Flipping the middle singular pair reverses
both overlaps, so their product cannot be made positive by convention.

To recover the signs, put the original weights $W_i,W_j$ back
in place of the two updates. The signal then traverses the whole
network, and its component along $a^*$ for input $d^*$ is positive.
Expanding $(a^*)^\top P d^*$ with
$P=\mathrm{pre}_j W_j M_{ij} W_i\mathrm{post}_i$ gives, up to
positive factors, the leading term
\[
 ((b_1^j)^\top W_j f_1)(h_1^\top W_i c_1^i).
\]
The two couplings are at worst polynomially small and the omitted
modes are exponentially smaller, so this product is positive.

To see how these couplings enter the overlaps, follow $f_1$
through $W_j$ and $\mathrm{pre}_j$. Since $M_{ij}h_1=\mu_1f_1$,
we have the exact identity
\[
 \sigma_1^i\, h_1^\top b_1^i
   =(a_1^i)^\top\mathrm{pre}_i h_1
   =\mu_1 (a_1^i)^\top\mathrm{pre}_j W_j f_1 .
\]
Both $a_1^i$ and $a_1^j$ align with $a^*$. Replacing the former
by the latter on the right gives
$\mu_1\sigma_1^j(b_1^j)^\top W_j f_1$ without changing the sign.
At the input end, $\mathrm{post}_j=M_{ij}W_i\mathrm{post}_i$ gives
\[
 \tau_1^j\, (c_1^j)^\top f_1
   =f_1^\top\mathrm{post}_j d_1^j
   =\mu_1 h_1^\top W_i\mathrm{post}_i d_1^j .
\]
Now $d_1^j$ and $d_1^i$ both align with $d^*$, so the second
overlap has the sign of $h_1^\top W_i c_1^i$. The two overlaps
therefore have positive product (Lemma~\ref{lem:samesign}), leaving
the sign of $z^*$ in every weight in \eqref{eq:o1}.

\paragraph{Summing over pairs.}
The common sign lets us add the magnitudes of the residual weights.
We still have to compare their sum with the Gauss--Newton part and
the errors. By \eqref{eq:taxs},
$Q_W=Q_W^{\mathrm{GN}}+2\sum_{\{i,j\}\in\mathcal S_{RES}}W^{\mathrm{RES}}_{ij}$,
where $Q_W^{\mathrm{GN}}$ is defined in \eqref{eq:e13}. Write
$|Q_\delta|=\max_{\mathfrak o}|Q_\delta(\mathfrak o,\mathfrak o)|$.

\begin{theorem}[Sign coherence]\phantomsection\label{thm:uncond}
Under \eqref{eq:kaiming}--\eqref{eq:teacher}, with probability $1-o(1)$,
$P\ne W^*$, all $g_{11}^i=(b_1^i)^\top G_i c_1^i$ are nonzero, $Q_W\ne0$ and
\begin{equation}\label{eq:samesign}
 \operatorname{sign}(W^{\mathrm{RES}}_{ij})=\operatorname{sign}(z^*)
 \qquad(\{i,j\}\in\mathcal S_{RES}).
\end{equation}
On this event,
\begin{equation}\label{eq:resdom}
 |Q_W^{\mathrm{GN}}|=o\Big(\sum_{\{i,j\}\in\mathcal S_{RES}}
 |W^{\mathrm{RES}}_{ij}|\Big),\qquad
 \frac{|Q_\delta|}{|Q_W|}=O\Big(\sqrt{\frac{\log d}{d}}\Big).
\end{equation}
\end{theorem}

The difference in scale comes from the number of times the contracting
product enters each term. Up to polynomial factors, \eqref{eq:g23}
bounds each Gauss--Newton weight by $\sigma_1(P)^2$ in magnitude and
each leading residual weight from below by $\sigma_1(P)|z^*|$.
The latter is exponentially larger since the teacher dominates $z^*$.
Each residual error is at most $O(\sqrt{\log d/d})$ times the
corresponding absolute weight. By \eqref{eq:samesign},
$\sum |W^{\mathrm{RES}}_{ij}|=|\sum W^{\mathrm{RES}}_{ij}|$ over the band,
so the same relative bound survives summation and the addition of the
smaller Gauss--Newton errors (Appendix~\ref{sec:appendix-g}).

It follows that $\mathrm Q_{2,\mathcal S}$ has the sign of $z^*$.
Replacing $P$ by $-P$ preserves its law and reverses the teacher
projection in \eqref{eq:zstar}. Since this projection dominates
$\sigma_1(P)$ with high probability, either sign occurs with probability
$1/2+o(1)$.

\subsection{Restoring the omitted pairs}\label{sec:outside}

The sign argument used three long segments. For adjacent layers the
middle product is the identity, so every singular direction can
contribute. Near the boundary the input or output direction
can change. The $O(L^{3/2})$ omitted residual pairs are fewer
than the order $L^2$ pairs in the band. To see how much larger
each term can be, we bound the three segment norms together,
then account for the updates and the residual projection.

\paragraph{Comparing different cuts of the chain.}
A small coupling at either cut can make $P$ much smaller than the
product of the three segment norms. Replacing the two weights by
updates can remove that small coupling. We therefore need to know
how often $\sigma_1^j\mu_1\tau_1^i$ can be large relative to
$\sigma_1(P)$.

Fix $i<j$ and condition on all layers except $W_i,W_j$.
In the local frames before orientation, $v=W_j^\top b_1^j$ and
$w=W_i c_1^i$ are independent $\mathcal N(0,I_d/d)$ vectors.
Testing $P$ against $a_1^j,d_1^i$ gives
\[
 \sigma_1(P)\ge \sigma_1^j\tau_1^i |v^\top M_{ij}w|.
\]
Project $w$ onto $h_1$, then $v$ onto the direction of $M_{ij}w$.
The standardized projections are
\[
 Z_2=\sqrt d\, h_1^\top w,\qquad
 Z_1=\sqrt d\,\frac{v^\top M_{ij}w}{\|M_{ij}w\|_2}.
\]
Given $w$, $Z_1$ is standard Gaussian. Hence $Z_1$ and $Z_2$ are
independent standard Gaussians. Since
$\|M_{ij}w\|_2\ge\mu_1|h_1^\top w|$, we obtain
\begin{equation}\label{eq:o6}
 \frac{\sigma_1^j\mu_1\tau_1^i}{d}
 \le \sigma_1(P)Y_{ij},\qquad
 Y_{ij}\stackrel{\mathrm{law}}=|Z_1Z_2|^{-1}
\end{equation}
by taking $Y_{ij}=1/|Z_1Z_2|$ for this pair.

The $Y_{ij}$ have
infinite mean, and different pairs share many weights.
For a fixed collection of $N$ pairs, we first exclude values above
$N\log^2 N$ by a union bound. The truncated means are $O(\log^2 N)$,
so Markov's inequality bounds the sum by $O(N\log^3 N)$
with high probability as $N$ grows. Both steps use only marginal
tails (Lemma~\ref{lem:reciprocal}).

\paragraph{How much of the residual is visible?}
For the omitted pairs we need only an upper bound on the two
updates. Each satisfies $\|u_i\|_{\mathrm{op}}\le(\pi/2)q(\mathfrak o)$.
For polar this follows from orthogonality after rescaling, and for
gradient and sign it follows from the Frobenius norm bound. Hence
\[
 \|u_j M_{ij} u_i\|_{\mathrm{op}}
 \le (\pi/2)^2 q(\mathfrak o)^2\mu_1 .
\]
This recovers both factors of $q$ even when the middle segment is short.
What remains is to bound the inner product with $R$.

Consider first two nearby interior layers.
Whatever happens in the short middle segment, the two long outer
products still select $a^*$ and $d^*$ up to a small error. Thus
we retain the scalar scale $|z^*|$.

If $i$ is near the input and $j$ is in the interior, we can still
project at the output. This leaves a vector of norm
$\|R^\top a^*\|_2$ in place of the scalar. At the other boundary
we obtain $\|Rd^*\|_2$. Since $d^*$ is uniform on the sphere,
$\mathbb E\|W^*d^*\|_2^2=\|W^*\|_F^2/d$, and similarly for $a^*$.
Markov's inequality and the lower bound on $|z^*|$ thus limit the
loss to a factor of order $\sqrt d$ up to logarithms.

Writing $B_{ij}$ for the residual factor in the table, the bounds
of Appendix~\ref{sec:appendix-h} take the common form
\[
 |t^{\mathrm{RES}}_{ij}|
 \le C q(\mathfrak o)^2 \sigma_1(P) Y_{ij} B_{ij}.
\]
Here a boundary layer is any layer outside $\mathcal I$.
\begin{center}
\begin{tabular}{lcc}
\hline
Omitted residual pairs & Count bound & Residual factor\\
\hline
Interior, gap $<\sqrt L$ & $O(L^{3/2})$ & $|z^*|$\\
One boundary layer, gap $\ge\sqrt L$ & $O(L^{3/2})$ &
$\max\{\|R^\top a^*\|_2,\|Rd^*\|_2\}$\\
Remaining pairs & $O(L)$ & $\|R\|_{\mathrm{op}}$\\
\hline
\end{tabular}
\end{center}
The last row costs up to a factor of order $d$ apart from logarithms.
In this case we bound $\|F_{ij}\|_*$ using the nuclear norm of the
longest segment and the operator norms of all other factors. The
long segment is nearly rank one, so its nuclear norm is asymptotic
to its operator norm. Only $O(L)$ pairs need this estimate.

\paragraph{A lower bound from many pairs.}
For the in-band sum a small coupling now helps. By \eqref{eq:g20},
a smaller product of couplings requires larger segment norms for
the same $P$. Count in-band pairs with both couplings at most
$\sqrt{2\log d/d}$ in magnitude. A Gaussian tail bound and Markov's
inequality on the number of exceptions show that at least half the
pairs qualify with high probability. Each then satisfies
\[
 \sigma_1^j\mu_1\tau_1^i\ge d\,\sigma_1(P)/(3\log d).
\]
In \eqref{eq:o1} the factor $d$ cancels, the residual projection
is close to $z^*$, and both overlaps have magnitude close to one.
By the common sign we may keep just these pairs for a lower bound.
The Gauss--Newton term and the remainder are lower order by
\eqref{eq:resdom}, giving
\begin{equation}\label{eq:o8}
 |\mathrm Q_{2,\mathcal S}(\mathfrak o)|
 \ge c_0\,q(\mathfrak o)^2\frac{L^2}{\log d}\,\sigma_1(P)|z^*|.
\end{equation}
After division by \eqref{eq:o8}, the largest error bound comes from pairs
with one boundary layer and a long middle segment. Including the
Gauss--Newton terms, Lemma~\ref{lem:band} gives
\begin{equation}\label{eq:bandmain}
 \frac{|\mathrm Q_2(\mathfrak o)-\mathrm Q_{2,\mathcal S}(\mathfrak o)|}
 {|\mathrm Q_{2,\mathcal S}(\mathfrak o)|}
 =O\!\left(\frac{\sqrt d\,\mathrm{polylog}(d)}{\sqrt L}\right)=o(1).
\end{equation}
Hence the full coefficient has the same sign as the restricted one,
and \eqref{eq:f1} and \eqref{eq:resdom} give Theorem~\ref{thm:fulltax}.

\paragraph{From two projections to one.}
For Corollary~\ref{cor:invariant}, each gradient inner product contains
just one projection along $b_1^i(c_1^i)^\top$. Thus
\[
 \sum_{i\in\mathcal I}\langle G_i,u_i^{\mathfrak o}\rangle_F
 = q(\mathfrak o)\Lambda_1(1+o(1)),\qquad
 \Lambda_1=\frac{2}{d}\sum_{i\in\mathcal I}|\bar g_{11}^i|.
\]
Each boundary layer still has one long segment. As in the second
row of the table, projecting at one end costs a factor of order
$\sqrt d$ up to logarithms. Comparing the product of the two segment norms with
$\sigma_1(P)$ costs another $\sqrt d$ divided by the magnitude
of a standard Gaussian. Summing over $O(\sqrt L)$ boundary layers
and comparing with the interior gives a relative bound of
$O(d\,\mathrm{polylog}(d)/\sqrt L)=o(1)$ with high probability
(Appendix~\ref{sec:appendix-h}). Dividing the quadratic term by the
square of this linear term cancels both factors of $q$.

%% file: experiments.tex
\section{Descent and curvature at finite depth}\label{sec:empirical}

\subsection{Curvature at initialization}

\begin{figure}[!ht]
\centering
\includegraphics[width=\linewidth]{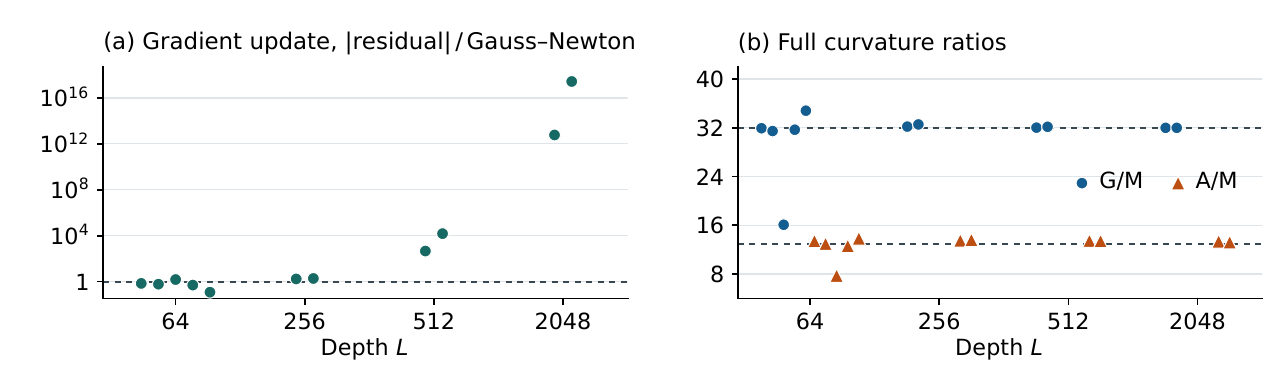}
\caption{Each panel uses the same eleven draws.
(a) Relative magnitudes of the two terms in \eqref{eq:tax} for $G$.
(b) Ratios of signed quadratic coefficients for the full network.
Dashed lines mark equality in (a) and the predictions of
Table~\ref{tab:arms} in (b).}
\label{fig:mechanism}
\end{figure}

The proof uses residual dominance, yet both terms in \eqref{eq:tax}
carry $q^2$ in their leading in-band contributions. Does the square
law emerge before the residual dominates? Figure~\ref{fig:mechanism}
compares eleven Gaussian draws of weights and teachers at width $32$,
where we predict gradient-to-polar ratios of $\sqrt{32}$ for
first-order descent and $32$ for curvature.

At depth $2048$ the residual dominates along $G$ on both draws.
All three curvatures are negative and the ratios round to $5.657$
and $32.00$ on each draw (Table~\ref{tab:lsweep}). On two further
draws at depth $1024$, $99.3\%$ and $96.6\%$ of the $431\,985$
in-band residual weights per draw had the sign of $z^*$ predicted
by \eqref{eq:samesign} (Appendix~\ref{sec:appendix-i}).

At depth $64$ the curvature ratio is already $31.47$--$34.81$
on the four draws where Gauss--Newton dominates along $G$.
On the only draw where the residual dominates, the curvature
ratio falls to $16.08$ and the first-order ratio to $3.79$.

\paragraph{Which projection predicts curvature?}
On this last draw the leading mode captures $80.5\%$ of gradient
energy on average over interior layers, versus over $99.9\%$ on
the draw with ratio $31.93$. In \eqref{eq:outline} this mode agrees
up to sign with $b_1^i(c_1^i)^\top$, the direction selected by the
surrounding rank-one products. On the draw with ratio $16.08$,
polar's mean absolute projection is $1/\sqrt{32}\approx0.177$
along the gradient mode but only $0.057$ along $b_1^i(c_1^i)^\top$.

To compare these projections, we supplement Table~\ref{tab:arms}
with four powers of the gradient singular values and an entrywise
reweighting (Appendix~\ref{sec:appendix-i}). Let $\hat b_i,\hat c_i$
be the leading singular vectors of $G_i$. We use each mean absolute projection
$x(u)$ over interior layers as a proxy for $q$, with
the mean operator norm as a baseline. If curvature magnitudes scale
as $x(u)^2$, the eight values of $|\mathrm Q_2(u)|/x(u)^2$ should
agree. We report the range of their max-to-min ratio over the five
draws and repeat for $|\mathrm Q_{2,\mathcal S}(u)|$.
\begin{center}
\begin{tabular}{lcc}
\hline
Quantity averaged over $\mathcal I$ & In-band spread & Full spread\\
\hline
Gradient mode $|\hat b_i^\top u_i\hat c_i|$ & $1.007$--$1.657$ & $1.002$--$1.773$\\
Surrounding products $|(b_1^i)^\top u_i c_1^i|$ & $1.019$--$1.241$ & $1.016$--$1.316$\\
Operator norm $\|u_i\|_{\mathrm{op}}$ & $2.057$--$2.326$ & $2.062$--$2.330$\\
\hline
\end{tabular}
\end{center}
Both projections give smaller spreads than the operator norm on every
draw. For the full form, the gradient mode gives the smaller spread
on four draws. On the draw with ratio $16.08$, the surrounding
products give the smaller spread, $1.316$ versus $1.773$.

\subsection{A step-size prediction at trained weights}

\begin{figure}[!ht]
\centering
\includegraphics[width=\linewidth]{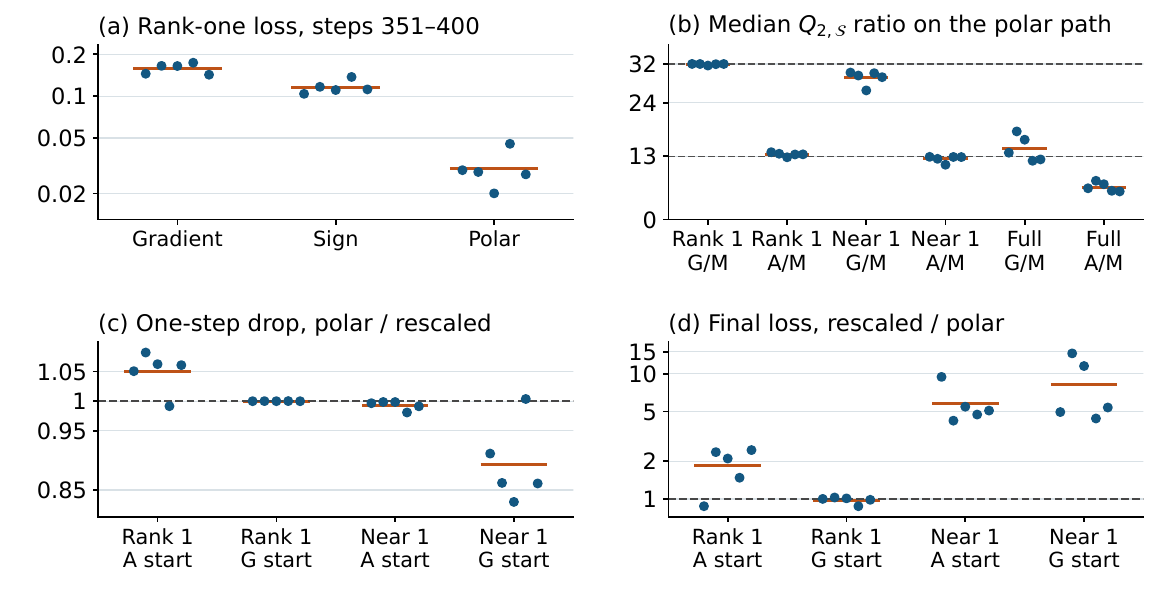}
\caption{Five seeds per group (dots) and means (bars), $d=32$, $L=64$, $s=0.01$.
Dashed lines mark predictions in (b) and equality in (c,d), where values above one favor polar.}

\label{fig:training_multiseed}
\end{figure}

How much of the curvature comparison survives training?
At a common learning rate on a rank-one target, polar has the
highest mean loss over steps 40--60 (Appendix~\ref{sec:appendix-i})
and the lowest over steps 351--400 (Figure~\ref{fig:training_multiseed}a).
By then the three rules are evaluating gradients at different weights.

To compare directions at the same point, we evaluate all three
every ten steps along the polar path. For each seed we take the
median in-band gradient-to-polar curvature ratio along this path.
Averaging over five seeds gives $31.93$ for rank-one, $29.16$ for
nearly rank-one and $14.54$ for full-rank Gaussian teachers
(Figure~\ref{fig:training_multiseed}b).

\paragraph{One step from a common checkpoint.}
For the two targets with ratios near $32$, can we use the step
sizes in Section~\ref{sec:results} to obtain similar loss decreases?
At each checkpoint trained with $\mathfrak o\in\{G,A\}$, we compare
switching to polar at $s$ with keeping $\mathfrak o$ at
$s'=s\,q(M)/q(\mathfrak o)$. We fix the ratio of step sizes before
training. Figure~\ref{fig:training_multiseed}c averages the resulting
decrease ratios (polar over rescaled) over five pairs. From gradient
checkpoints on the nearly rank-one target the mean is $0.894$.
Can the full curvature explain the gap?

\begin{remark}[Measuring the local response]\phantomsection\label{rem:practice}
At each checkpoint we compute $Q_1$ and the full $\mathrm Q_2$ in
$O(L)$ matrix products by propagating the first three coefficients
of the product polynomial (Appendix~\ref{sec:appendix-i}).
\end{remark}

\begin{samepage}
On the nearly rank-one target, we compare $hQ_1$ for polar at
$h=s$ and the original rule at $h=s'$. From gradient checkpoints
the mean ratio is $1.003$. Including the full quadratic correction
in $hQ_1-h^2\mathrm Q_2$ brings the prediction to $0.901$, close
to the observed $0.894$. From sign checkpoints the prediction
moves from $1.045$ to $0.990$, close to the measured $0.993$
despite a mean ratio of $1.295$ for $h^2\mathrm Q_2$
(Appendix~\ref{sec:appendix-i}).
\par\end{samepage}

\smallskip\noindent\textbf{After the first step.}\enspace
Even similar decreases leave the branches at different weights.
Each recomputes its direction there, keeping its learning rate fixed.
After 3000 steps polar has lower loss in all ten nearly rank-one
pairs. Mean final loss ratios (rescaled over polar) are $5.79$
from sign and $8.17$ from gradient checkpoints. On the rank-one
target from gradient checkpoints the first decrease and final loss
ratios are $1.000$ and $0.98$ (Figure~\ref{fig:training_multiseed}c,d).

%% file: discussion.tex
\section{Discussion}\label{sec:discussion}

Long products select which components reach the output and align
the signs of the dominant interactions at initialization. The
projection that predicts relative descent thus enters relative
curvature twice, once from each layer of a pair.

How long must the products be? Restoring nearby and boundary pairs
can change measured curvatures appreciably while barely changing
their ratio. Do these pairs themselves obey a square law?

The products change with each step. Almost all of a polar update's
squared length lies outside the leading gradient mode. How much
does this component change what other layers transmit on the next step?

%% file: disclosure.tex
\clearpage
\section*{AI usage}
We formulated the research question. We used Kimi, Gemini, and GPT to refine and
verify the proofs and develop the experimental code. For example, we
asked for help deriving intermediate bounds on singular vector alignment
and writing code to compare Taylor predictions with measured one-step
loss decreases. We also received help checking experimental summaries
and editing the text and figures.

%% file: appendix-proofs.tex
\setcounter{equation}{0}
\renewcommand{\theequation}{A.\arabic{equation}}
\renewcommand{\theHequation}{A.\arabic{equation}}

\section{Singular coordinates and perturbations}\label{sec:appendix-a}

To compare the gradient and the output variation in the same coordinates,
fix layer $i$ in \eqref{eq:chain} and write
\begin{equation}\label{eq:a3}
 \mathrm{pre}_i=\sum_k\sigma_k^i a_k^i b_k^{i\top},\qquad
 \mathrm{post}_i=\sum_l\tau_l^i c_l^i d_l^{i\top}.
\end{equation}
All singular decompositions use orthonormal bases and decreasing singular
values. Empty products are identities. For $i<j$ set
\begin{equation}\label{eq:a4}
 M_{ij}=W_{j-1}\cdots W_{i+1}=\sum_r\mu_r f_rh_r^\top,\qquad
 F_{ij}(u_i,u_j)=\mathrm{pre}_j u_j M_{ij}u_i\mathrm{post}_i .
\end{equation}
Write $F_i(u)=\mathrm{pre}_i u\,\mathrm{post}_i$ and
$\bar G=(d/2)G_i=\mathrm{pre}_i^\top R\,\mathrm{post}_i^\top$.
In calculations at one layer we suppress $i$ and write
$\bar b_k=b_k^i$, $\bar c_l=c_l^i$,
$\bar g_{kl}=\bar b_k^\top\bar G\bar c_l$.
Positive rescaling preserves the three directions in Table~\ref{tab:arms}
when we use the same SVD completion. We denote them by $\bar u^{\mathfrak o}$.
Where $\bar g_{11}\ne0$ let
\begin{equation}\label{eq:a7}
 \mathcal R=\bar G-\bar g_{11}\bar b_1\bar c_1^\top,\qquad
 \bar\rho=\|\mathcal R\|_F/|\bar g_{11}|.
\end{equation}
The ratio $\bar\rho$ measures how much of the gradient lies outside
the coordinate transmitted in the rank-one example. For the projection
estimates in Appendix~\ref{sec:appendix-b} we will assume
\begin{equation}\label{eq:a8}
 \bar\rho^2=\sum_{(k,l)\ne(1,1)}\bar g_{kl}^2/\bar g_{11}^2
 \le C_{\sqrt L}\le\kappa ,
\end{equation}
where $\kappa\le1/256$ and $C_{\sqrt L}$ may depend on the layer.
The equality follows from orthonormality. Proposition~\ref{prop:c1}
will verify the bound uniformly in the interior.

\begin{lemma}[Leading singular vectors]\phantomsection\label{lem:a1}
If $d\ge2$ and $\bar\rho\le1/2$, the leading singular pair
$(\varphi_1,\psi_1)$ of $\bar G$ satisfies
\[
 \max\{\sin\angle(\varphi_1,\bar b_1),\sin\angle(\psi_1,\bar c_1)\}
 \le 2\sqrt2\,\bar\rho.
\]
Also $\sigma_2(\bar G)\le\bar\rho|\bar g_{11}|$ and
$\sigma_1(\bar G)-\sigma_2(\bar G)\ge(1-2\bar\rho)|\bar g_{11}|$.
\end{lemma}
\begin{proof}
By Weyl's inequality \citep{weyl1912}, perturbing the rank-one term by
$\mathcal R$ moves each singular value by at most
$\|\mathcal R\|_{\mathrm{op}}\le\bar\rho|\bar g_{11}|$.
This proves the spectral bounds. The separation in Wedin's theorem
\citep{wedin1972perturbation} is at least
$\min\{|\bar g_{11}|-\sigma_2(\bar G),\sigma_1(\bar G)\}
\ge(1-\bar\rho)|\bar g_{11}|$.
The two residual norms are at most $\|\mathcal R\|_F$ each, so the
root sum of the squared sines is at most
$\sqrt2\,\bar\rho/(1-\bar\rho)$.
\end{proof}

\begin{lemma}[A uniform direction]\phantomsection\label{lem:a2}
Let $w$ be uniform on $S^{d-1}$. For fixed $\alpha>0$ and sufficiently
large $d$, with probability at least $1-2d^{-\alpha/\pi}$,
\[
 \|w\|_1=\sqrt{2d/\pi}\big(1+O(\sqrt{\alpha\log d/d})\big).
\]
Also $\mathbb P(\|w\|_\infty>2\sqrt{\alpha\log d/d})\le2d^{1-\alpha}$.
\end{lemma}
\begin{proof}
The first coordinate has density on $(-1,1)$
\begin{equation}\label{eq:a27}
 p_d(x)=c_d(1-x^2)^{(d-3)/2},\qquad
 c_d=\frac{\Gamma(d/2)}{\sqrt\pi\,\Gamma((d-1)/2)}\le\sqrt d .
\end{equation}
Integration and Stirling's formula give
$\mathbb E\|w\|_1=d\Gamma(d/2)/(\sqrt\pi\,\Gamma((d+1)/2))
=\sqrt{2d/\pi}(1+1/(4d)+O(d^{-2}))$.
For a function with Lipschitz constant $K$, spherical concentration
\citep{ledoux2001concentration} bounds the two-sided tail about its mean
by $2\exp(-(d-1)t^2/(2K^2))$. Take $K=\sqrt d$ and
$t=\sqrt{2d\alpha\log d/(\pi(d-1))}$ for the first claim.
For the second apply the same bound to each coordinate with $K=1$
and take a union bound.
\end{proof}

\begin{lemma}[Gradient coordinates]\phantomsection\label{lem:a3}
With $s_{kl}=a_k^{i\top}R d_l^i$ and $g_{kl}^i=b_k^{i\top}G_i c_l^i$,
\begin{equation}\label{eq:a7b}
 \bar g_{kl}=\sigma_k^i\tau_l^i s_{kl},\qquad
 g_{kl}^i=(2/d)\bar g_{kl}.
\end{equation}
\end{lemma}
\begin{proof}
Substitute $\mathrm{pre}_i b_k^i=\sigma_k^i a_k^i$ and
$\mathrm{post}_i^\top c_l^i=\tau_l^i d_l^i$ into $\bar b_k^\top\bar G\bar c_l$.
\end{proof}

\begin{lemma}[First variation]\phantomsection\label{lem:a4}
For $\sigma_1^i\tau_1^i>0$ let
$\varepsilon=\sigma_2^i/\sigma_1^i$ and $\eta=\tau_2^i/\tau_1^i$.
Writing $\mathfrak c(u)=\bar b_1^\top u\bar c_1$, we have
\[
 F_i(u)=\sigma_1^i\tau_1^i\mathfrak c(u)a_1^id_1^{i\top}+\mathcal R(u),
 \qquad \|\mathcal R(u)\|_F\le\sigma_1^i\tau_1^i
 \max(\varepsilon,\eta)\|u\|_F.
\]
\end{lemma}
\begin{proof}
In the orthonormal basis $a_k^id_l^{i\top}$ the coefficients are
$\sigma_k^i\tau_l^i\,\bar b_k^\top u\bar c_l$.
Outside $(1,1)$ the multiplier is at most
$\max(\sigma_2^i\tau_1^i,\sigma_1^i\tau_2^i)$. Parseval gives the bound,
attained at $u=\bar b_2\bar c_1^\top$ if $\varepsilon\ge\eta$.
\end{proof}

A small Frobenius error need not prevent many sign changes. For the
projection it suffices to control their combined weight.
\begin{lemma}[Sign changes]\phantomsection\label{lem:a5}
Under \eqref{eq:a8}, let $\mathcal M$ contain exactly the entries where
$\bar G$ and $\bar g_{11}\bar b_1\bar c_1^\top$ have different signs.
Then
\[
 \sum_{(m,n)\in\mathcal M}|(\bar b_1)_m(\bar c_1)_n|\le d\sqrt{C_{\sqrt L}}.
\]
\end{lemma}
\begin{proof}
At each such entry the rank-one term has magnitude at most
$|\mathcal R_{mn}|$, including when either entry is zero. Sum and use
$\sum_{m,n}|\mathcal R_{mn}|\le d\|\mathcal R\|_F$.
\end{proof}

\section{Projections of the three updates}\label{sec:appendix-b}
\setcounter{equation}{0}
\renewcommand{\theequation}{B.\arabic{equation}}
\renewcommand{\theHequation}{B.\arabic{equation}}
In a mixed term a singular vector of the middle product replaces
$\bar c_1$ as a test direction. We allow an arbitrary replacement $f$.
\begin{theorem}[Projections of the updates]\phantomsection\label{thm:arm}
Let $d\ge2$, $\bar g_{11}\ne0$ and assume \eqref{eq:a8}.
For any unit vector $f$ write
\begin{equation}\label{eq:b1r}
 f=(\bar c_1^\top f)\bar c_1+\sqrt{1-\nu_f}\,w_f,\qquad
 \nu_f=|\bar c_1^\top f|^2,
\end{equation}
with $w_f$ a unit vector orthogonal to $\bar c_1$, arbitrary if $\nu_f=1$.
Assume
\begin{equation}\label{eq:b1br}
 \|\bar b_1\|_1\|\bar c_1\|_1
 =\frac{2d}{\pi}\big(1+O(\sqrt{\log d/d})\big).
\end{equation}
Write $\varsigma=\operatorname{sign}(\bar g_{11})$
and $\mathfrak c_f(u)=\bar b_1^\top uf$. Then
\begin{equation}\label{eq:b3r}
\begin{aligned}
\mathfrak c_f(\bar u^{\mathfrak o})
 &= q(\mathfrak o)\big(\varsigma\,\bar c_1^\top f+\widetilde\varrho_f(\mathfrak o)\big),\\
|\mathfrak c_f(\bar u^{\mathfrak o})|
 &= q(\mathfrak o)\big(\sqrt{\nu_f}+\varrho(\mathfrak o)\big),
\end{aligned}
\qquad
q(M)=\frac1{\sqrt d},\quad q(A)=\frac2\pi,\quad q(G)=1.
\end{equation}
The reverse triangle inequality gives
$|\varrho(\mathfrak o)|\le|\widetilde\varrho_f(\mathfrak o)|$.
Both errors satisfy the following bounds.
\begin{equation}\label{eq:b4r}
\begin{aligned}
|\widetilde\varrho_f(M)|&\le e(M)=O\big(\sqrt{C_{\sqrt L}}\big),\\
|\widetilde\varrho_f(G)|&\le e(G)=O\big(\sqrt{C_{\sqrt L}}\big),\\
|\widetilde\varrho_f(A)|&\le e(A)
=O\Big(\sqrt{\frac{\log d}{d}}+\sqrt{C_{\sqrt L}}+\sqrt{1-\nu_f}\Big).
\end{aligned}
\end{equation}
\end{theorem}

\begin{proof}
\emph{Gradient.} By \eqref{eq:a7}--\eqref{eq:a8},
\[
 \bar b_1^\top\bar u^G f
 =\frac{\varsigma\,\bar c_1^\top f+
             \bar b_1^\top\mathcal R f/|\bar g_{11}|}
            {\sqrt{1+\bar\rho^2}}
 =\varsigma\,\bar c_1^\top f+O(\bar\rho).
\]

\emph{Polar factor.} Write $U=\mathrm{polar}(\bar G)$ with any fixed
orthogonal completion. Choose the leading singular pair so that
$\bar b_1^\top\varphi_1\ge0$. Since the contribution of the remaining
singular vectors to $\bar b_1^\top\bar G\bar c_1$ is bounded by
$\sigma_2(\bar G)<|\bar g_{11}|$, we have
$\varsigma\bar c_1^\top\psi_1>0$.
Lemma~\ref{lem:a1} and $U^\top\varphi_1=\psi_1$ give
\[
 \|U^\top\bar b_1-\varsigma\bar c_1\|_2
 \le \|\bar b_1-\varphi_1\|_2+\|\psi_1-\varsigma\bar c_1\|_2
 \le 8\bar\rho .
\]
In particular $\varsigma\bar b_1^\top U\bar c_1=1-O(\bar\rho^2)$
by the unit vector identity. Testing against $f$ and dividing by
$\sqrt d$ gives the stated error, uniformly over completions.

\emph{Entrywise sign.} Each sign change costs at most twice the
corresponding weight in Lemma~\ref{lem:a5}. Hence
\[
 \left|\bar b_1^\top\bar u^A\bar c_1
 -\frac{\varsigma}{d}\|\bar b_1\|_1\|\bar c_1\|_1\right|
 \le 2\sqrt{C_{\sqrt L}}.
\]
The contribution of the orthogonal component in \eqref{eq:b1r}
is at most $\sqrt{1-\nu_f}\|\bar u^A\|_{\mathrm{op}}\le\sqrt{1-\nu_f}$.
Apply \eqref{eq:b1br} and divide by the constant $q(A)=2/\pi$.
\end{proof}

\section{Spectral decay in Gaussian products}\label{sec:appendix-c}
\setcounter{equation}{0}
\renewcommand{\theequation}{C.\arabic{equation}}
\renewcommand{\theHequation}{C.\arabic{equation}}

By \eqref{eq:a7b} every gradient coordinate outside $(1,1)$ contains
a smaller singular value of a surrounding product. We first control
the spectral tail of one segment.

\begin{lemma}[Spectral tail of a Gaussian product]\phantomsection\label{lem:sgap}
Let $W_1,\dots,W_\ell$ have independent $\mathcal N(0,1/d)$ entries, let
$M:=W_\ell\cdots W_1$, and
\begin{equation}\label{eq:c3a}
t(M):=\sum_{k=2}^d\frac{\sigma_k(M)^2}{\sigma_1(M)^2}.
\end{equation}
There is an absolute $d_0\ge2$ such that for every $d\ge d_0$ and $\ell\ge1$,
with probability at least $1-2d^2e^{-\ell/(300d)}$,
\begin{equation}\label{eq:c3b}
t(M)\le e^{-\ell/(4d)},\qquad
\frac{\sigma_2(M)}{\sigma_1(M)}\le e^{-\ell/(8d)}.
\end{equation}
\end{lemma}

\begin{proof}
Since
$\|\Lambda^2M\|_F^2=\sum_{1\le j<k\le d}\sigma_j(M)^2\sigma_k(M)^2
\ge\sigma_1(M)^2\sum_{k\ge2}\sigma_k(M)^2$,
\begin{equation}\label{eq:c3d}
t(M)\le\frac{\|\Lambda^2M\|_F^2}{\sigma_1(M)^4}.
\end{equation}

\emph{Numerator.} For a basis pair $(e_j,e_k)$, expanding the area norm layer
by layer gives $\|Me_j\wedge Me_k\|_2^2=\prod_{r=1}^\ell A_r$, where,
conditionally on the first $r-1$ layers and with $(u_{r-1},v_{r-1})$ an
orthonormal basis of $\mathrm{span}(M_{r-1}e_j,M_{r-1}e_k)$,
\begin{equation}\label{eq:c3e}
A_r=\|W_ru_{r-1}\wedge W_rv_{r-1}\|_2^2
=\|W_ru_{r-1}\|_2^2\,\big\|P_{(W_ru_{r-1})^\perp}W_rv_{r-1}\big\|_2^2.
\end{equation}
By orthogonal invariance the $A_r$ are i.i.d., each $\stackrel{\mathrm{law}}=XY$
with $X\sim\chi_d^2/d$ and $Y\sim\chi_{d-1}^2/d$ independent. For
$q\in[-\frac1{16},\frac14]$, the Gamma identity
$\mathbb E[(\chi_m^2)^q]=2^q\Gamma(\frac m2+q)/\Gamma(\frac m2)$ and the
Digamma expansions $\psi(x)=\log x-\frac1{2x}+O(x^{-2})$,
$\psi'(x)=\frac1x+O(x^{-2})$ give
\begin{equation}\label{eq:c3f}
\log\mathbb E[X^q]=\frac{-q+q^2}{d}+O(d^{-2}),\qquad
\log\mathbb E[Y^q]=\frac{-2q+q^2}{d}+O(d^{-2}),
\end{equation}
so at $q=\frac18$,
\begin{equation}\label{eq:c3g}
\log\mathbb E[(XY)^{1/8}]=\frac{-3q+2q^2}{d}+O(d^{-2})
=-\frac{11}{32d}+O(d^{-2}).
\end{equation}
Using $(\sum_ia_i)^{1/8}\le\sum_ia_i^{1/8}$ for $a_i\ge0$,
\begin{equation}\label{eq:c3h}
\mathbb E\big[\|\Lambda^2M\|_F^{1/4}\big]
\le\sum_{j<k}\mathbb E\big[\|Me_j\wedge Me_k\|_2^{1/4}\big]
=\binom d2\big(\mathbb E[(XY)^{1/8}]\big)^\ell
\le d^2\exp\Big(-\frac{11\ell}{32d}+O\Big(\frac{\ell}{d^2}\Big)\Big),
\end{equation}
and Markov's inequality gives, for $d\ge d_0$,
\begin{equation}\label{eq:c3i}
\mathbb P\big(\|\Lambda^2M\|_F^2>e^{-5\ell/(2d)}\big)
=\mathbb P\big(\|\Lambda^2M\|_F^{1/4}>e^{-10\ell/(32d)}\big)
\le d^2e^{-\ell/(40d)},
\end{equation}
where the last step uses $-\frac{\ell}{32d}+O(\frac{\ell}{d^2})\le-\frac{\ell}{40d}$
for $d\ge d_0$.

\emph{Denominator.} $\sigma_1(M)^2\ge\|Me_1\|_2^2=\prod_{r=1}^\ell X_r$ with
$X_r\stackrel{\mathrm{i.i.d.}}{\sim}\chi_d^2/d$, and \eqref{eq:c3f} with
$-p=-\frac1{16}$ gives
$\log\mathbb E[X^{-p}]=\frac{p+p^2}{d}+O(d^{-2})=\frac{17}{256d}+O(d^{-2})$,
so Markov's inequality gives, for $d\ge d_0$,
\begin{equation}\label{eq:c3j}
\mathbb P\big(\sigma_1(M)^2<e^{-9\ell/(8d)}\big)
\le\mathbb P\big(\|Me_1\|_2^{-2p}>e^{18\ell/(256d)}\big)
\le\exp\Big(-\frac{\ell}{256d}+O\Big(\frac{\ell}{d^2}\Big)\Big)
\le e^{-\ell/(300d)}.
\end{equation}

\emph{Combination.} On the intersection of the complements of
\eqref{eq:c3i} and \eqref{eq:c3j}, of probability at least
$1-2d^2e^{-\ell/(300d)}$, substituting into \eqref{eq:c3d} gives
\begin{equation}\label{eq:c3k}
t(M)\le\frac{e^{-5\ell/(2d)}}{\big(e^{-9\ell/(8d)}\big)^2}=e^{-\ell/(4d)}.
\end{equation}
\end{proof}

\section{Uniform bounds for interior layers}\label{sec:appendix-d}
\setcounter{equation}{0}
\renewcommand{\theequation}{D.\arabic{equation}}
\renewcommand{\theHequation}{D.\arabic{equation}}

The same layer enters many products. We impose the single-segment
estimate simultaneously on all segments used by the band
\eqref{eq:sets}, in the depth window of \eqref{eq:kaiming},
\begin{equation}\label{eq:c1}
 d^{11/5}\lesssim L,\qquad L/d^{5/2}\to0.
\end{equation}
Let $\mathcal Q$ require \eqref{eq:c3b} for every segment of length at
least $\sqrt L-1$ and \eqref{eq:b1br} at every $i\in\mathcal I$ with
the absolute constant from Lemma~\ref{lem:a2} at $\alpha=6\pi$.
These conditions are invariant under changes of singular vector signs.
A union bound over at most $L^2$ segments and $2L$ singular lines gives
\begin{equation}\label{eq:c9}
 \mathbb P_W(\mathcal Q^{\mathsf c})
 \le 2L^2 d^2 e^{-(\sqrt L-1)/(300d)}+4Ld^{-6}
 \le C L^2(e^{-c\sqrt L/d}+d^{-5})=o(1).
\end{equation}
Indeed, orthogonal invariance gives the Haar distribution of each
line, and $\sqrt L/d\gtrsim d^{1/10}$ absorbs the polynomial prefactor.
On $\mathcal Q$ the two outer products at each interior layer satisfy
\begin{equation}\label{eq:c3}
 t_\sigma^i:=t(\mathrm{pre}_i),\quad t_\tau^i:=t(\mathrm{post}_i),\qquad
 \max(t_\sigma^i,t_\tau^i)\le 2 e^{-\sqrt L/(4d)}.
\end{equation}
For all $\{i,j\}\in\mathcal S_{RES}$, $i<j$, we also have
\begin{equation}\label{eq:c3c}
 \mu_2/\mu_1\le e^{-(\sqrt L-1)/(8d)}\le e^{-c d^{1/10}}.
\end{equation}

To transfer these bounds to the gradient in \eqref{eq:a7b}, we must
also compare the residual coordinates multiplying the singular values.
For $i\in\mathcal I$ write $\gamma=\max_{k,l}|s_{kl}/s_{11}|$ at layer
$i$. The mixed terms use two different layers, for which we define
\[
 \gamma_{\mathrm x}=
 \max_{\substack{i,j\in\mathcal I\\|i-j|\ge\sqrt L}}
 \ \max_{(k,l)\ne(1,1)}
 \left|\frac{a_k^{i\top}R d_l^j}{a_1^{i\top}R d_1^j}\right|.
\]
Lemma~\ref{lem:gamma} controls both ratios using only the segment
bounds above and the events in Appendix~\ref{sec:appendix-g}.

\begin{proposition}[Uniform gradient approximation]\phantomsection\label{prop:c1}
Under \eqref{eq:teacher} and \eqref{eq:c1}, on
$\mathcal Q\cap\bigcap_{r=1}^4\mathcal E_r$, the following estimates
hold uniformly over $i\in\mathcal I$ for large $d$:
\begin{equation}\label{eq:c7}
 S_i:=\sum_{(k,l)\ne(1,1)}
 \left(\frac{\sigma_k^i\tau_l^i}{\sigma_1^i\tau_1^i}\right)^2
 =(1+t_\sigma^i)(1+t_\tau^i)-1,\qquad
 \sqrt{S_i}\le e^{-c d^{1/10}},
\end{equation}
\begin{equation}\label{eq:c5}
 C_{\sqrt L}:=\sum_{(k,l)\ne(1,1)}
 \left(\frac{\sigma_k^i\tau_l^i s_{kl}}{\sigma_1^i\tau_1^i s_{11}}\right)^2
 =\bar\rho^2\le S_i\gamma^2\le e^{-c d^{1/10}}\le\kappa.
\end{equation}
\end{proposition}
\begin{proof}
The sum including $(1,1)$ factors into the two sums of squared
singular value ratios, giving \eqref{eq:c7} by \eqref{eq:c3}.
By Lemma~\ref{lem:gamma} the denominator is nonzero and
$\gamma\le6d\log^2 d$. Substitute \eqref{eq:a7b} in \eqref{eq:a8}
and use $S_i\le5e^{-\sqrt L/(4d)}$ for large $d$.
Finally Lemma~\ref{lem:a4} gives
\begin{equation}\label{eq:c13}
 \|\mathcal R(u)\|_F\le\sigma_1^i\tau_1^i\sqrt{S_i}\|u\|_F
\end{equation}
since $S_i$ contains both squared second-to-first ratios.
\end{proof}

\section{Interactions between layers}\label{sec:appendix-e}
\setcounter{equation}{0}
\renewcommand{\theequation}{E.\arabic{equation}}
\renewcommand{\theHequation}{E.\arabic{equation}}

Use the counting sets in \eqref{eq:sets}. We allow different rules at
the two positions, writing $u_i=\bar u_i^{\mathfrak o_1}$ and
$u_j=\bar u_j^{\mathfrak o_2}$ even on the Gauss--Newton diagonal,
where these denote the first and second arguments. Put
\begin{equation}\label{eq:e1}
 t^{\mathrm{GN}}_{ij}=\frac1d\langle F_i(u_i),F_j(u_j)\rangle_F,\qquad
 t^{\mathrm{RES}}_{ij}=\frac1d\langle R,F_{ij}(u_i,u_j)\rangle_F .
\end{equation}
The first sum is ordered and includes the diagonal. In the second
we write each unordered pair once, with $i=i_-<j=i_+$.
For a common rule,
\begin{equation}\label{eq:e3}
 \mathrm Q_{2,\mathcal S}=\sum_{(i,j)\in\mathcal S_{GN}}t^{\mathrm{GN}}_{ij}
 +2\sum_{\{i,j\}\in\mathcal S_{RES}}t^{\mathrm{RES}}_{ij}.
\end{equation}

Use the following notation for the leading term of each first variation:
\begin{equation}\label{eq:e4}
 \mathfrak c_i=b_1^{i\top}u_i c_1^i,\quad
 \varsigma_i=\operatorname{sign}(g_{11}^i),\quad
 A_i=\sigma_1^i\tau_1^i\mathfrak c_i a_1^id_1^{i\top},\quad
 \mathcal R_i=F_i(u_i)-A_i.
\end{equation}
Write $\vartheta_{ij}=(a_1^{i\top}a_1^j)(d_1^{i\top}d_1^j)$ and
$\bar z^{ij}_{kl}=a_k^{i\top}R d_l^j$.
For $i<j$ let $U_{ij}=u_jM_{ij}u_i$ and
\begin{equation}\label{eq:e6}
 \mathfrak c^{(r)}_{f,j}=b_1^{j\top}u_jf_r,\qquad
 \mathfrak c^{(r)}_{g,i}=h_r^\top u_i c_1^i .
\end{equation}
We omit the superscript for $r=1$.

The two leading weights are
\begin{equation}\label{eq:e8}
W^{\mathrm{GN}}_{ij}:=\frac1d\,\sigma_1^i\tau_1^i\sigma_1^j\tau_1^j\,
\varsigma_i\varsigma_j\,\vartheta_{ij},
\end{equation}
\begin{equation}\label{eq:e9}
W^{\mathrm{RES}}_{ij}:=\frac1d\,\sigma_1^{i_+}\tau_1^{i_-}\,\mu_1\,
\bar z^{i_+i_-}_{11}\,\varsigma_{i_+}\varsigma_{i_-}\,
(c_1^{i_+\top}f_1)(h_1^{\top}b_1^{i_-}),
\end{equation}
with signs given by the leading gradient coordinates. The remainders
below separate projection errors from discarded singular modes.
The lines marked $:=$ are exact. The final estimates in \eqref{eq:e10}
and \eqref{eq:e11} hold under \eqref{eq:teacher} and \eqref{eq:c1} on
$\mathcal Q\cap\bigcap_{r=1}^4\mathcal E_r$.
\begin{equation}\label{eq:e10}
\begin{aligned}
\delta^{\mathrm{GN}}_{ij}
&:=\frac1d\,\sigma_1^i\tau_1^i\sigma_1^j\tau_1^j\,\vartheta_{ij}
\Big[\frac{\mathfrak c_i\mathfrak c_j}{q(\mathfrak o_1)q(\mathfrak o_2)}
-\varsigma_i\varsigma_j\Big]\\
&\quad+\frac1{q(\mathfrak o_1)q(\mathfrak o_2)}\,\frac1d\,
\big(\langle A_i,\mathcal R_j\rangle_F+\langle\mathcal R_i,A_j\rangle_F
+\langle\mathcal R_i,\mathcal R_j\rangle_F\big)\\
&=\frac1d\,\sigma_1^i\tau_1^i\sigma_1^j\tau_1^j\,
\Big[O\big(e(\mathfrak o_1)+e(\mathfrak o_2)\big)
+O\big(e^{-c\,d^{1/10}}\big)\Big],
\end{aligned}
\end{equation}
\begin{equation}\label{eq:e11}
\begin{aligned}
\delta^{\mathrm{RES}}_{ij}
&:=\frac1d\,\sigma_1^{i_+}\tau_1^{i_-}\Big\{\bar z^{i_+i_-}_{11}
\Big[\sum_{r=1}^{d}\mu_r\,
\frac{\mathfrak c^{(r)}_{f,j}\mathfrak c^{(r)}_{g,i}}
{q(\mathfrak o_1)q(\mathfrak o_2)}
-\mu_1\,\varsigma_{i_+}\varsigma_{i_-}\,
(c_1^{i_+\top}f_1)(h_1^{\top}b_1^{i_-})\Big]\\
&\quad+\frac1{q(\mathfrak o_1)q(\mathfrak o_2)}\,
\frac1{\sigma_1^{i_+}\tau_1^{i_-}}
\sum_{(k,l)\ne(1,1)}\sigma_k^{i_+}\tau_l^{i_-}\,
\big(b_k^{i_+\top}U_{ij}c_l^{i_-}\big)\,
\bar z^{i_+i_-}_{kl}\Big\}\\
&=\frac1d\,\sigma_1^{i_+}\tau_1^{i_-}\mu_1\,|\bar z^{i_+i_-}_{11}|\,
\Big[O\big(e(\mathfrak o_1)+e(\mathfrak o_2)\big)
+O\big(e^{-c\,d^{1/10}}\big)\Big].
\end{aligned}
\end{equation}

Retain the signs when summing the remainders:
\begin{equation}\label{eq:e12}
Q_\delta:=\sum_{(i,j)\in\mathcal S_{GN}}\delta^{\mathrm{GN}}_{ij}
+2\sum_{\{i,j\}\in\mathcal S_{RES}}\delta^{\mathrm{RES}}_{ij},\qquad
|Q_\delta|:=\max_{\mathfrak o\in\{A,M,G\}}
\big|Q_\delta(\mathfrak o,\mathfrak o)\big|,
\end{equation}
and the weighted sum of the main terms is independent of the update rule:
\begin{equation}\label{eq:e13}
Q_W:=\sum_{(i,j)\in\mathcal S_{GN}}W^{\mathrm{GN}}_{ij}
+2\sum_{\{i,j\}\in\mathcal S_{RES}}W^{\mathrm{RES}}_{ij}.
\end{equation}

\begin{lemma}[The pairing lemma]\phantomsection\label{lem:pairing}
At any tuple with nonzero leading gradient coordinates on $\mathcal I$, for each choice of
the two rules and each pair in the respective sums,
\begin{equation}\label{eq:e14}
t^{\mathrm{GN}}_{ij}=q(\mathfrak o_1)q(\mathfrak o_2)
\big(W^{\mathrm{GN}}_{ij}+\delta^{\mathrm{GN}}_{ij}\big),\qquad
t^{\mathrm{RES}}_{ij}=q(\mathfrak o_1)q(\mathfrak o_2)
\big(W^{\mathrm{RES}}_{ij}+\delta^{\mathrm{RES}}_{ij}\big),
\end{equation}
and summing as in \eqref{eq:e3} gives
\begin{equation}\label{eq:e15}
\sum_{(i,j)\in\mathcal S_{GN}}t^{\mathrm{GN}}_{ij}
+2\sum_{\{i,j\}\in\mathcal S_{RES}}t^{\mathrm{RES}}_{ij}
=q(\mathfrak o_1)q(\mathfrak o_2)\big(Q_W+Q_\delta\big).
\end{equation}
\end{lemma}

\begin{proof}
For the Gauss--Newton term expand the inner product of
$A_i+\mathcal R_i$ and $A_j+\mathcal R_j$. The leading inner product
is $\sigma_1^i\tau_1^i\sigma_1^j\tau_1^j\mathfrak c_i\mathfrak c_j\vartheta_{ij}$.
For the residual term expand first in the two outer singular bases,
then in the middle one:
\begin{equation}\label{eq:e21}
\begin{aligned}
 d\,t^{\mathrm{RES}}_{ij}
 &=\sum_{k,l}\sigma_k^j\tau_l^i
   (b_k^{j\top}U_{ij}c_l^i)\,\bar z^{ji}_{kl},\\
 b_1^{j\top}U_{ij}c_1^i
 &=\sum_r\mu_r\mathfrak c^{(r)}_{f,j}\mathfrak c^{(r)}_{g,i}.
\end{aligned}
\end{equation}
Separating the displayed weights gives \eqref{eq:e14} by the definitions
\eqref{eq:e10}--\eqref{eq:e11}. Summation gives \eqref{eq:e15}.

The identities are now proved. To bound the remainders, work on the
intersection specified above. In the Gauss--Newton term both projections
use the original layer directions. Apply \eqref{eq:b3r} at layer $i$
with $f=c_1^i$. Since $\nu_f=1$ and
$\varsigma_i=\operatorname{sign}(\bar g_{11})$ by \eqref{eq:a7b}, this gives
\begin{equation}\label{eq:e17}
\mathfrak c_i=q(\mathfrak o_1)\big(\varsigma_i+\varrho_i\big),\qquad
|\varrho_i|\le e_i(\mathfrak o_1),
\end{equation}
where the factor $q(\mathfrak o_1)$ also multiplies the error.
This matters for the polar update, for which $q(M)=d^{-1/2}$.

For the remaining part of $F_i(u_i)$, \eqref{eq:c13} and \eqref{eq:c7} give
\begin{equation}\label{eq:e18}
\|\mathcal R_i\|_F\le\sqrt{S_i}\,\sigma_1^i\tau_1^i\,\|u_i\|_F
\le\sqrt{S_i}\,\sigma_1^i\tau_1^i,\qquad
\sqrt{S_i}\le e^{-c\,d^{1/10}}.
\end{equation}

After division by $q(\mathfrak o_1)q(\mathfrak o_2)$ the error in
$\mathfrak c_i\mathfrak c_j$ is at most $e_i+e_j+e_ie_j$.
All terms containing $\mathcal R_i$ or $\mathcal R_j$ retain exponential
decay by \eqref{eq:e18}, since $1/(q(\mathfrak o_1)q(\mathfrak o_2))\le d$.
This proves the estimate in \eqref{eq:e10}.

In the residual term the middle segment changes both test directions.
Apply the signed identity in \eqref{eq:b3r} at $j$ with test direction
$f_1$ and to the transposed gradient at $i$ with test direction $h_1$,
transporting the SVD completion by transposition. This gives
\begin{equation}\label{eq:e22}
\mathfrak c_{f,j}=q(\mathfrak o_2)\big(\varsigma_{i_+}\,
(c_1^{i_+\top}f_1)+\varrho_{f,j}\big),\qquad
\mathfrak c_{g,i}=q(\mathfrak o_1)\big(\varsigma_{i_-}\,
(h_1^{\top}b_1^{i_-})+\varrho_{g,i}\big),
\end{equation}
with $|\varrho_{f,j}|\le e_j(\mathfrak o_2)$ and
$|\varrho_{g,i}|\le e_i(\mathfrak o_1)$. For the sign update the remainder
$e_j(A)$ of \eqref{eq:b4r} contains the term $\sqrt{1-\nu_f}$ with
$\nu_f=|c_1^{i_+\top}f_1|^2$; by Lemma~\ref{lem:galign} \eqref{eq:g10},
$\sqrt{1-\nu_f}=\sin\angle(c_1^{i_+},f_1)=O\big(e^{-c'd^{1/10}}\big)$, so it is
absorbed into the error in \eqref{eq:e11}. In the GN half $\nu_f=1$ and the
term vanishes.

The $r\ge2$ contribution to the second line of \eqref{eq:e21} is at most
$\mu_2$ in magnitude, since both updates have operator norm at most one.
In the first line Cauchy--Schwarz bounds the sum outside $(1,1)$ by
\[
 \sigma_1^j\tau_1^i |\bar z_{11}^{ji}|\gamma_{\mathrm x}
 \sqrt{(1+t_\sigma^j)(1+t_\tau^i)-1}\,\|U_{ij}\|_F .
\]
Here $\|U_{ij}\|_F\le\mu_1$. By \eqref{eq:c3}, \eqref{eq:c3c} and
Lemma~\ref{lem:gamma}, both errors remain exponentially small relative
to $\sigma_1^j\tau_1^i\mu_1|\bar z_{11}^{ji}|$ in the first line,
even after division by the two $q$ factors. This proves \eqref{eq:e11}.
\end{proof}

\section{Factorization and ratios inside the band}\label{sec:appendix-f}
\setcounter{equation}{0}
\renewcommand{\theequation}{F.\arabic{equation}}
\renewcommand{\theHequation}{F.\arabic{equation}}
\begin{theorem}[In-band factorization and ratios]\phantomsection\label{thm:tax}
Use the directions in Table~\ref{tab:arms}. Their block norms are at most
one at fixed weights and equal one almost surely under \eqref{eq:kaiming}.

\emph{1.} At every weight tuple with $g_{11}^i\ne0$ at every layer and every rule
$\mathfrak o\in\{A,M,G\}$,
\begin{equation}\label{eq:f1r}
\mathrm{Q}_{2,\mathcal S}(\mathfrak o)=q(\mathfrak o)^2
\big(Q_W+Q_\delta\big),
\end{equation}
where $Q_W$ of \eqref{eq:e13} is independent of the update rule.

\emph{2.} Under the Gaussian law in \eqref{eq:kaiming} with \eqref{eq:teacher}, along the window
\eqref{eq:c1}, nondegeneracy ($P\ne W^*$, $g_{11}^i\ne0$ at every layer, and
$Q_W\ne0$) holds and
\begin{equation}\label{eq:f2r}
\frac{\big|Q_\delta\big|}{\big|Q_W\big|}
=O\Big(\sqrt{\frac{\log d}{d}}\Big)\longrightarrow0
\end{equation}
with probability $1-o(1)$. Consequently, on the same event, for any two rules
\begin{equation}\label{eq:f3r}
\frac{\mathrm{Q}_{2,\mathcal S}(\mathfrak o)}
{\mathrm{Q}_{2,\mathcal S}(\mathfrak o')}
=\frac{q(\mathfrak o)^2}{q(\mathfrak o')^2}\big(1+o(1)\big),
\end{equation}
that is
\begin{equation}\label{eq:f4r}
\frac{\mathrm{Q}_{2,\mathcal S}(G)}{\mathrm{Q}_{2,\mathcal S}(M)}
\sim d,\qquad
\frac{\mathrm{Q}_{2,\mathcal S}(A)}{\mathrm{Q}_{2,\mathcal S}(M)}
\sim\frac{4d}{\pi^2},\qquad
\frac{\mathrm{Q}_{2,\mathcal S}(A)}{\mathrm{Q}_{2,\mathcal S}(G)}
\to\frac{4}{\pi^2},
\end{equation}
and eventually
\begin{equation}\label{eq:f5r}
\big|\mathrm{Q}_{2,\mathcal S}(M)\big|
<\big|\mathrm{Q}_{2,\mathcal S}(A)\big|
<\big|\mathrm{Q}_{2,\mathcal S}(G)\big|.
\end{equation}
\end{theorem}

\begin{proof}\textbf{of Theorem~\ref{thm:tax}.}
Take $\mathfrak o_1=\mathfrak o_2=\mathfrak o$ in \eqref{eq:e15}.
This gives \eqref{eq:f1r} at fixed weights. On the event of
Lemma~\ref{lem:gevents}, the sign argument and the relative error
estimate in Appendix~\ref{sec:appendix-g} give $Q_W\ne0$ and
\eqref{eq:f2r}. Dividing two instances of \eqref{eq:f1r} leaves
the ratio of $q^2$ times
\[
 \frac{1+Q_\delta(\mathfrak o,\mathfrak o)/Q_W}
 {1+Q_\delta(\mathfrak o',\mathfrak o')/Q_W}=1+o(1).
\]
The constants in \eqref{eq:b3r} give \eqref{eq:f4r} and the strict
ordering in \eqref{eq:f5r} for sufficiently large $d$.
\end{proof}

\section{Sign coherence and residual dominance}\label{sec:appendix-g}
\setcounter{equation}{0}
\renewcommand{\theequation}{G.\arabic{equation}}
\renewcommand{\theHequation}{G.\arabic{equation}}

To prove Theorem~\ref{thm:uncond} we need a lower bound on the
denominator in \eqref{eq:f2r}. We first align the residual projections
with $z^*$, then determine the sign of the middle overlaps. Once
the residual weights have a common sign, their absolute values add.

\subsection{Choosing signs and controlling the random factors}

Throughout this appendix assume \eqref{eq:teacher}. Choose singular
frames locally as measurable functions of each segment alone, using the
standard basis for empty products. Gaussian products have simple singular
values almost surely for nonempty segments, since their laws have densities.
For the full product use an independent fair common sign for its leading
singular pair. All distributional calculations for the local frames use
these local choices before alignment.

The top singular pair of the chain product $P=\sigma_1(P)a^*d^{*\top}+\cdots$
is fixed with $a^{*\top}Pd^*=\sigma_1(P)>0$, and the layer frames are taken in
the aligned gauge
\begin{equation}\label{eq:g1}
a_1^{i\top}a^*>0,\qquad d_1^{i\top}d^*>0,\qquad i\in[\sqrt L,\,L-\sqrt L].
\end{equation}
The weights, remainders and absolute couplings are invariant under these
paired sign changes. We use the aligned frames for signed identities only. Set
\begin{equation}\label{eq:g2}
z^*:=a^{*\top}(P-W^*)d^*.
\end{equation}

We add four events to $\mathcal Q$. The first two separate the
network and teacher contributions to $z^*$. The other two keep the
couplings between segments from being too small and the layer norms
from being too large when we compare singular vectors.
\begin{equation}\label{eq:g3}
\mathcal E_1:=\{\sigma_1(P)\le e^{-L/(10d)}\},
\end{equation}
\begin{equation}\label{eq:g4}
\mathcal E_2:=\{|a^{*\top}W^*d^*|\ge\|W^*\|_F/(d\log^2 d)\},
\end{equation}
\begin{equation}\label{eq:g5}
\begin{aligned}
\mathcal E_3:=\{&|b_1^{i\top}W_ic_1^i|\ge d^{-10}\ \forall i\}\\
&\cap\{|b_1^{i_+\top}W_{i_+}f_1|\ge d^{-10},\
|h_1^\top W_{i_-}c_1^{i_-}|\ge d^{-10}\ \forall\{i,j\}\in\mathcal S_{RES}\},
\end{aligned}
\end{equation}
\begin{equation}\label{eq:g6}
\mathcal E_4:=\{\max_{1\le i\le L}\|W_i\|_{\mathrm{op}}\le3\}.
\end{equation}

\begin{lemma}[The events have probability $1-o(1)$]\phantomsection\label{lem:gevents}
Along the window \eqref{eq:c1},
$\mathbb P(\mathcal Q\cap\mathcal E_1\cap\mathcal E_2\cap\mathcal E_3\cap
\mathcal E_4)=1-o(1)$.
\end{lemma}

\begin{proof}
$\mathbb P(\mathcal Q^{\mathsf c})=o(1)$ by the frame estimate \eqref{eq:c9}.
All layer products are invertible almost surely. In the local frames,
conditional on all other layers, $s_{11}^i$ is an affine Gaussian with
variance $(\sigma_1^i\tau_1^i)^2/d>0$. Thus $g_{11}^i\ne0$ at every layer
and $P\ne W^*$ almost surely. Each gradient entry is also nonzero almost
surely by the same conditioning, since both outer factors are invertible.

For $\mathcal E_1$: the $L$ factors of $\|Pe_r\|_2$ are conditionally
$\sqrt{\chi_d^2/d}$ and independent, since the unit vector $u_{k-1}$ is
determined by $W_1,\dots,W_{k-1}$, so
\begin{equation}\label{eq:g7}
\mathbb E\|Pe_r\|_2
=\Big(\mathbb E\sqrt{\frac{\chi_d^2}{d}}\Big)^L
=\Big(\frac{\sqrt2\,\Gamma((d+1)/2)}{\sqrt d\,\Gamma(d/2)}\Big)^L
\le e^{-L/(5d)}.
\end{equation}
Since $\sigma_1(P)\le\|P\|_F\le\sum_r\|Pe_r\|_2$, Markov's inequality gives
\begin{equation}\label{eq:g8}
\mathbb P\big(\sigma_1(P)>e^{-L/(10d)}\big)
\le d\,e^{-L/(10d)}\le d\,e^{-cd^{6/5}}=o(1).
\end{equation}

For $\mathcal E_2$ we first bound $\|W^*d^*\|_2$ from below,
then project onto $a^*$.

Bi-orthogonal invariance $UPV^\top\overset d=P$ for independent Haar
$U,V$ makes $(a^*,d^*)$ jointly Haar on
$\mathbb S^{d-1}\times\mathbb S^{d-1}$, independent of $W^*$. Write
$d^*\stackrel{\mathrm{law}}=g/\|g\|_2$ with $g\sim\mathcal N(0,I_d)$. Diagonalizing
$W^{*\top}W^*=\sum_{k=1}^d\sigma_k(W^*)^2v_kv_k^\top$ and setting
$w_k:=\sigma_k(W^*)^2/\|W^*\|_F^2\in[0,1]$ (so $\sum_kw_k=1$) gives
$\|W^*g\|_2^2/\|W^*\|_F^2\stackrel{\mathrm{law}}=\sum_{k=1}^dw_kZ_k^2$ with
$Z_k\stackrel{\mathrm{i.i.d.}}{\sim}\mathcal N(0,1)$. By concavity of
$x\mapsto\log(1+2\lambda x)$ on $[0,1]$,
$\log(1+2\lambda w_k)\ge w_k\log(1+2\lambda)$ for $\lambda>0$, so
\begin{equation}\label{eq:g4b}
\mathbb E\Big[\exp\Big(-\lambda\frac{\|W^*g\|_2^2}{\|W^*\|_F^2}\Big)\Big]
=\prod_{k=1}^d(1+2\lambda w_k)^{-1/2}
\le(1+2\lambda)^{-1/2}.
\end{equation}
Taking $\lambda:=\frac18\log^2d$ and applying Markov's inequality yields
$\mathbb P(\|W^*g\|_2<2\|W^*\|_F/\log d)\le e^{1/2}(1+\frac14\log^2d)^{-1/2}=O(1/\log d)=o(1)$;
combining with $\mathbb P(\|g\|_2>2\sqrt d)\le e^{-cd}$ gives
\begin{equation}\label{eq:g4a}
\|W^*d^*\|_2\ge\|W^*\|_F/(\sqrt d\log d)
\end{equation}
with probability $1-o(1)$. Conditional on $v:=W^*d^*\ne0$, the independent Haar
vector $a^*$ has marginal density $p_d(x)\le c_d\le\sqrt d$ along $v/\|v\|_2$ by
\eqref{eq:a27} (for $d\ge3$), so
$\mathbb P(|a^{*\top}v|<\|v\|_2/(\sqrt d\log d))\le 2c_d/(\sqrt d\log d)=O(1/\log d)=o(1)$,
giving \eqref{eq:g4}.

For $\mathcal E_3$, in the local frames $b_1^i$ and $c_1^i$ are independent of $W_i$, so
$b_1^{i\top}W_ic_1^i\sim\mathcal N(0,1/d)$ conditionally, and
\begin{equation}\label{eq:g5a}
\mathbb P\big(|b_1^{i\top}W_ic_1^i|\le d^{-10}\big)
\le\sqrt{2/\pi}\,d^{-9.5};
\end{equation}
the same holds for the couplings with $f_1,h_1$ in place of $c_1^i$.
The union bound over $L+2|\mathcal S_{RES}|\ll d^5$ couplings gives failure
$O(L^2d^{-9.5})=o(1)$.

For $\mathcal E_4$: the Gaussian operator-norm tail
$\mathbb P(\|W_i\|_{\mathrm{op}}>3)\le e^{-cd}$ and the union bound over
$L\ll d^{5/2}$ layers give failure $o(1)$.
\end{proof}

\subsection{Alignments}

\begin{lemma}[Frame alignments]\phantomsection\label{lem:galign}
On $\mathcal Q\cap\mathcal E_3\cap\mathcal E_4$,
\begin{equation}\label{eq:g9}
\|a_1^i-a^*\|_2,\,\|d_1^i-d^*\|_2\le O\big(e^{-c'd^{1/10}}\big),\qquad
i\in[\sqrt L,\,L-\sqrt L],
\end{equation}
\begin{equation}\label{eq:g10}
|c_1^{i_+\top}f_1|=1-O\big(e^{-c'd^{1/10}}\big),\qquad
|h_1^\top b_1^{i_-}|=1-O\big(e^{-c'd^{1/10}}\big),\qquad
\{i,j\}\in\mathcal S_{RES}.
\end{equation}
\end{lemma}

\begin{proof}
Project $Pd^*=\sigma_1(P)a^*$ onto the orthogonal complement of $a_1^i$.
This removes the leading term of $\mathrm{pre}_i$, leaving a matrix of
operator norm $\sigma_2^i$. Testing $P$ on $a_1^i,d_1^i$ gives the
complementary lower bound:
\begin{equation}\label{eq:g11}
\begin{aligned}
 \sigma_1(P)\sin\angle(a^*,a_1^i)
 &\le \sigma_2^i\|W_i\|_{\mathrm{op}}\tau_1^i,\\
 \sigma_1(P)&\ge |a_1^{i\top}Pd_1^i|
 =\sigma_1^i\tau_1^i|b_1^{i\top}W_ic_1^i|.
\end{aligned}
\end{equation}
Dividing gives a sine at most $3d^{10}\sigma_2^i/\sigma_1^i$ by
$\mathcal E_3,\mathcal E_4$. This is exponentially small by
\eqref{eq:c3}. The orientation in \eqref{eq:g1} bounds the vector
distance by $\sqrt2$ times the sine. Apply the same argument to
$P^\top$ for $d_1^i$.

For $i<j$ in the residual sum use
$\mathrm{post}_j=M_{ij}W_i\mathrm{post}_i$. Projecting onto $f_1^\perp$
and testing on $f_1,d_1^i$ now gives
\[
 \tau_1^j\sin\angle(c_1^j,f_1)\le\mu_2\|W_i\|_{\mathrm{op}}\tau_1^i,
 \qquad
 \tau_1^j\ge\mu_1\tau_1^i|h_1^\top W_i c_1^i|.
\]
Thus the sine is at most $3d^{10}\mu_2/\mu_1$, which is exponentially
small by \eqref{eq:c3c}. The transpose identity
$\mathrm{pre}_i^\top=M_{ij}^\top W_j^\top\mathrm{pre}_j^\top$
gives the same estimate for $b_1^i,h_1$, proving \eqref{eq:g10}.
\end{proof}

Alignment controls absolute errors. For the relative estimates in
Appendices~\ref{sec:appendix-d} and~\ref{sec:appendix-e} we also need
a lower bound on the leading residual coordinate.
\begin{lemma}[Ratios of residual coordinates]\phantomsection\label{lem:gamma}
On $\mathcal Q\cap\mathcal E_1\cap\mathcal E_2\cap\mathcal E_3\cap\mathcal E_4$,
\begin{equation}\label{eq:ggamma}
\gamma\le6d\log^2d,\qquad\gamma_{\mathrm{x}}\le6d\log^2d.
\end{equation}
\end{lemma}

\begin{proof}
By \eqref{eq:teacher}, $e^{-L/(10d)}/\|W^*\|_F\le e^{-L/(20d)}$.
On $\mathcal E_1$,
\begin{equation}\label{eq:gg1}
\|P-W^*\|_{\mathrm{op}}\le\|W^*\|_{\mathrm{op}}+\|P\|_{\mathrm{op}}
\le\|W^*\|_F+e^{-L/(10d)}\le2\|W^*\|_F,
\end{equation}
so every residual coordinate obeys
\begin{equation}\label{eq:gg2}
\big|a_k^{i\top}(P-W^*)d_l^j\big|\le\|P-W^*\|_{\mathrm{op}}\le2\|W^*\|_F.
\end{equation}
On $\mathcal E_1\cap\mathcal E_2$, using $a^{*\top}Pd^*=\sigma_1(P)$,
\begin{equation}\label{eq:gg3}
|z^*|
=\big|\sigma_1(P)-a^{*\top}W^*d^*\big|
\ge\big|a^{*\top}W^*d^*\big|-\sigma_1(P)
\ge\frac{\|W^*\|_F}{2d\log^2d}.
\end{equation}
Lemma~\ref{lem:galign} gives $\|a_1^i-a^*\|_2=O(e^{-c'd^{1/10}})$ and
$\|d_1^j-d^*\|_2=O(e^{-c'd^{1/10}})$ for every counted $i,j$, so expanding
$a_1^{i\top}(P-W^*)d_1^j$ around $a^{*\top}(P-W^*)d^*=z^*$,
\begin{equation}\label{eq:gg4}
\big|a_1^{i\top}(P-W^*)d_1^j\big|
\ge|z^*|-O\big(\|P-W^*\|_{\mathrm{op}}\,e^{-c'd^{1/10}}\big)
\ge\frac{\|W^*\|_F}{3d\log^2d}.
\end{equation}
Dividing \eqref{eq:gg2} by \eqref{eq:gg4} gives \eqref{eq:ggamma} for both
$\gamma$ and $\gamma_{\mathrm{x}}$.
\end{proof}

\begin{lemma}[Leading residual projections]\phantomsection\label{lem:zbar}
On $\mathcal Q\cap\mathcal E_1\cap\mathcal E_2\cap\mathcal E_3\cap\mathcal E_4$,
\begin{equation}\label{eq:g15}
s_{11}^i=z^*\big(1+o(1)\big),\qquad
\bar z_{11}^{i_+i_-}=z^*\big(1+o(1)\big),
\end{equation}
uniformly over the band and over $\{i,j\}\in\mathcal S_{RES}$, and
$|z^*|\ge\|W^*\|_F/(2d\log^2d)$.
\end{lemma}

\begin{proof}
For any two interior indices, including $i=j$, \eqref{eq:g9} gives
\begin{equation}\label{eq:g16}
 |a_1^{j\top}R d_1^i-z^*|
 \le(\|a_1^j-a^*\|_2+\|d_1^i-d^*\|_2)\|R\|_{\mathrm{op}}
 \le O(e^{-c'd^{1/10}})\|W^*\|_F=o(|z^*|),
\end{equation}
using \eqref{eq:gg1} and \eqref{eq:gg3}.
\end{proof}

\subsection{Sign coherence and the same-sign residual sum}

\begin{lemma}[All residual main terms share one sign]\phantomsection\label{lem:samesign}
On the intersection event, every $\{i,j\}\in\mathcal S_{RES}$ satisfies
\begin{equation}\label{eq:g17}
\operatorname{sign}\big(W^{\mathrm{RES}}_{ij}\big)=\operatorname{sign}(z^*),
\qquad
\varsigma_i=\operatorname{sign}(z^*),
\qquad
(c_1^{i_+\top}f_1)(h_1^\top b_1^{i_-})=1-O\big(e^{-c'd^{1/10}}\big).
\end{equation}
\end{lemma}

\begin{proof}
The sign of $W^{\mathrm{RES}}_{ij}$ of \eqref{eq:e9} factors as
\begin{equation}\label{eq:g17a}
\operatorname{sign}\big(W^{\mathrm{RES}}_{ij}\big)
=\operatorname{sign}\big(\bar z_{11}^{i_+i_-}\big)\,
\varsigma_{i_+}\varsigma_{i_-}\,
\operatorname{sign}\big((c_1^{i_+\top}f_1)(h_1^\top b_1^{i_-})\big).
\end{equation}
Lemma~\ref{lem:zbar} gives
$\operatorname{sign}(\bar z_{11}^{i_+i_-})=\operatorname{sign}(z^*)$ and
$\varsigma_i=\operatorname{sign}(s_{11}^i)=\operatorname{sign}(z^*)$, so
$\varsigma_{i_+}\varsigma_{i_-}=+1$. To determine the sign of the
remaining product of overlaps, use the following three factorizations.
\begin{equation}\label{eq:g18}
P=\mathrm{pre}_{i_+}W_{i_+}M_{i_-i_+}W_{i_-}\mathrm{post}_{i_-},\quad
\mathrm{post}_{i_+}=M_{i_-i_+}W_{i_-}\mathrm{post}_{i_-},\quad
\mathrm{pre}_{i_-}=\mathrm{pre}_{i_+}W_{i_+}M_{i_-i_+}
\end{equation}
We first relate each overlap to a coupling. Set $i=i_-$,
$j=i_+$ and write $\varepsilon_d=e^{-c d^{1/10}}$, reducing $c$ as
needed. Since $\|d_1^j-d_1^i\|_2+\|a_1^j-a_1^i\|_2=O(\varepsilon_d)$
by \eqref{eq:g9}, the last two identities imply
\[
\begin{aligned}
 \frac{\tau_1^j}{\mu_1\tau_1^i}\,f_1^\top c_1^j
 &=\frac{h_1^\top W_i\mathrm{post}_i d_1^j}{\tau_1^i}
 =h_1^\top W_i c_1^i+O(\varepsilon_d),\\
 \frac{\sigma_1^i}{\mu_1\sigma_1^j}\,h_1^\top b_1^i
 &=\frac{a_1^{i\top}\mathrm{pre}_j W_j f_1}{\sigma_1^j}
 =b_1^{j\top}W_jf_1+O(\varepsilon_d).
\end{aligned}
\]
Indeed $\|W_i\|_{\mathrm{op}},\|W_j\|_{\mathrm{op}}\le3$ and both
couplings have magnitude at least $d^{-10}$ on $\mathcal E_3$.
Neither error can reverse the corresponding sign. Hence
\begin{equation}\label{eq:g19}
\operatorname{sign}(c_1^{i_+\top}f_1)
=\operatorname{sign}(h_1^\top W_{i_-}c_1^{i_-}),\qquad
\operatorname{sign}(h_1^\top b_1^{i_-})
=\operatorname{sign}(b_1^{i_+\top}W_{i_+}f_1),
\end{equation}
and the first identity in \eqref{eq:g18} relates the two couplings via
\begin{equation}\label{eq:g20}
\sigma_1(P)=\sigma_1^{i_+}\mu_1\tau_1^{i_-}
(b_1^{i_+\top}W_{i_+}f_1)(h_1^\top W_{i_-}c_1^{i_-})
+O\big(e^{-cd^{1/10}}\sigma_1^{i_+}\mu_1\tau_1^{i_-}\big).
\end{equation}
To obtain \eqref{eq:g20}, replace $(a^*,d^*)$ in $a^{*\top}Pd^*$
by $(a_1^j,d_1^i)$ at cost $O(\varepsilon_d\sigma_1(P))$.
In the first identity of \eqref{eq:g18} replacing $M_{ij}$ by
$\mu_1 f_1 h_1^\top$ then costs at most $9\sigma_1^j\mu_2\tau_1^i$.
Submultiplicativity gives $\sigma_1(P)\le 9\sigma_1^j\mu_1\tau_1^i$,
so \eqref{eq:c3c} absorbs both errors. Their relative size is
$O(d^{20}\varepsilon_d)=o(1)$ by $\mathcal E_3$. Hence
$(b_1^{i_+\top}W_{i_+}f_1)(h_1^\top W_{i_-}c_1^{i_-})>0$, and with
\eqref{eq:g19},
\begin{equation}\label{eq:g21}
\operatorname{sign}\big((c_1^{i_+\top}f_1)(h_1^\top b_1^{i_-})\big)=+1,
\end{equation}
with magnitude $|c_1^{i_+\top}f_1||h_1^\top b_1^{i_-}|
=1-O(e^{-c'd^{1/10}})$ by \eqref{eq:g10}.
\end{proof}

\subsection{Controlling the relative error}

\begin{lemma}[Relative error]\phantomsection\label{lem:criterion}
On the intersection event of Lemma~\ref{lem:gevents},
\begin{equation}\label{eq:gcrit}
\frac{|Q_\delta|}{|Q_W|}
=O\Big(\sqrt{\frac{\log d}{d}}\Big).
\end{equation}
\end{lemma}

\begin{proof}
Testing $P$ as in \eqref{eq:g11} and applying submultiplicativity
to \eqref{eq:g18} give, on $\mathcal E_3\cap\mathcal E_4$,
\[
 \sigma_1^i\tau_1^i\le d^{10}\sigma_1(P),\qquad
 \sigma_1^{i_+}\tau_1^{i_-}\mu_1\ge\sigma_1(P)/9.
\]
Hence
\begin{equation}\label{eq:g23}
|W^{\mathrm{GN}}_{ij}|\le\frac1d\sigma_1^i\tau_1^i\sigma_1^j\tau_1^j
\le d^{19}\sigma_1(P)^2,
\qquad
|W^{\mathrm{RES}}_{ij}|\ge\frac{\sigma_1(P)|z^*|}{9d}\big(1+o(1)\big),
\end{equation}
and on $\mathcal E_1\cap\mathcal E_2$,
\begin{equation}\label{eq:g24}
\frac{|Q_W^{\mathrm{GN}}|}{|Q_W^{\mathrm{RES}}|}
\le\frac{C d^{20}\sigma_1(P)}{|z^*|}
\le\frac{2C d^{21}\log^2d\,\sigma_1(P)}{\|W^*\|_F}
\le e^{-cd^{6/5}}=o(1).
\end{equation}
Here $Q_W^{\mathrm{RES}}$ is the unordered sum before doubling.
The constant $C$ absorbs $|\mathcal S_{GN}|/|\mathcal S_{RES}|=2+o(1)$.
With every $W^{\mathrm{RES}}_{ij}$ sharing one sign by Lemma~\ref{lem:samesign},
\begin{equation}\label{eq:g25}
|Q_W|=\big|Q_W^{\mathrm{GN}}+2Q_W^{\mathrm{RES}}\big|
=2(1-o(1))\sum_{\{i,j\}\in\mathcal S_{RES}}|W^{\mathrm{RES}}_{ij}|.
\end{equation}
The remainders obey, from \eqref{eq:e10}--\eqref{eq:e11} and \eqref{eq:g10},
\begin{equation}\label{eq:g26}
|\delta^{\mathrm{GN}}_{ij}|
\le O\Big(\sqrt{\frac{\log d}{d}}\Big)\,
\frac1d\sigma_1^i\tau_1^i\sigma_1^j\tau_1^j,
\qquad
|\delta^{\mathrm{RES}}_{ij}|
\le O\Big(\sqrt{\frac{\log d}{d}}\Big)|W^{\mathrm{RES}}_{ij}|,
\end{equation}
so
\begin{equation}\label{eq:g27}
|Q_\delta|
\le e^{-cd^{6/5}}\sum_{\{i,j\}\in\mathcal S_{RES}}|W^{\mathrm{RES}}_{ij}|
+O\Big(\sqrt{\frac{\log d}{d}}\Big)
\sum_{\{i,j\}\in\mathcal S_{RES}}|W^{\mathrm{RES}}_{ij}|,
\end{equation}
where the first term collects $|Q_\delta^{\mathrm{GN}}|$ by summing the envelope in \eqref{eq:g26} as in \eqref{eq:g23}--\eqref{eq:g24}. Dividing \eqref{eq:g27} by \eqref{eq:g25} gives
\eqref{eq:gcrit}.
\end{proof}

\begin{proof}\textbf{of Theorem~\ref{thm:uncond}.}
Lemma~\ref{lem:samesign} gives \eqref{eq:samesign}.
Equation~\eqref{eq:g24} and Lemma~\ref{lem:criterion} give the two
estimates in \eqref{eq:resdom}.
\end{proof}

\section{Removal of the band restriction}\label{sec:appendix-h}
\setcounter{equation}{0}
\renewcommand{\theequation}{H.\arabic{equation}}
\renewcommand{\theHequation}{H.\arabic{equation}}

The complementary second-order form is
\begin{equation}\label{eq:h0}
\mathrm{Q}_{2,\mathcal S^c}(\mathfrak o):=\mathrm{Q}_2(\mathfrak o)
-\mathrm{Q}_{2,\mathcal S}(\mathfrak o).
\end{equation}
The comparison of segment norms with $\sigma_1(P)$ in Step~1 below
costs a reciprocal product of Gaussian magnitudes. Its mean is infinite,
and pairs share layers, so we control the sum by marginal tails alone.
\begin{lemma}[Truncated reciprocal-product sum]\phantomsection\label{lem:reciprocal}
For $N\ge 3$, let $Y_1,\dots,Y_N$ be arbitrary jointly dependent random variables, each
equal in law to $|Z_1Z_2|^{-1}$ for independent standard Gaussians $Z_1,Z_2$.
Then
\begin{equation}\label{eq:h1}
\mathbb P\Big(\sum_{\alpha=1}^NY_\alpha\le CN\log^3N\Big)
\ge1-\frac{C}{\log N}.
\end{equation}
\end{lemma}

\begin{proof}
Conditional on $Z_1$, the bounded density of $Z_2$ gives
$\mathbb P(Y_\alpha>t\mid Z_1)\le\min(1,C/(t|Z_1|))$
for a representation of any one marginal. Integrating on
$|Z_1|\le1/t$, $1/t<|Z_1|\le1$ and $|Z_1|>1$ gives
$\mathbb P(Y_\alpha>t)\le C(\log t)/t$ for $t\ge2$.
For $M=N\log^2 N$ a union bound therefore gives
$\mathbb P(\max_\alpha Y_\alpha>M)\le CN\log M/M=O(1/\log N)$.
Also
\[
 \mathbb E\sum_{\alpha=1}^N\min(Y_\alpha,M)
 =N\int_0^M\mathbb P(Y_1>t)\,dt\le C N\log^2M .
\]
Apply Markov's inequality at $CN\log^3 N$. Outside the two exceptional
events the truncated and original sums agree and satisfy \eqref{eq:h1}.
\end{proof}

\begin{lemma}[Band removal]\phantomsection\label{lem:band}
Under \eqref{eq:kaiming}, \eqref{eq:teacher} and \eqref{eq:c1}, uniformly over
$\mathfrak o\in\{A,M,G\}$,
\begin{equation}\label{eq:h2}
\frac{|\mathrm{Q}_{2,\mathcal S^c}(\mathfrak o)|}
{|\mathrm{Q}_{2,\mathcal S}(\mathfrak o)|}
=O\!\left(\frac{\sqrt d\,\mathrm{polylog}(d)}{\sqrt L}\right)=o(1)
\end{equation}
with probability $1-o(1)$.
\end{lemma}

\begin{proof}
\emph{Step 1 (the per-pair comparison).} Use local frames before alignment
as in Appendix~\ref{sec:appendix-g}. With the boundary conventions
$\mathrm{pre}_L=\mathrm{post}_1=I_d$, $\sigma_1^L=\tau_1^1=1$ and
$a_1^L=b_1^L=c_1^1=d_1^1=e_1$, condition on all layers except $W_{i_+}$ and
$W_{i_-}$. The vectors
\begin{equation}\label{eq:h2a}
v:=W_{i_+}^\top b_1^{i_+}\sim\mathcal N\big(0,\tfrac1dI_d\big),\qquad
w:=W_{i_-}c_1^{i_-}\sim\mathcal N\big(0,\tfrac1dI_d\big)
\end{equation}
are conditionally independent. Set $Z_2=\sqrt d\,h_1^\top w$ and
$Z_1=\sqrt d\,v^\top M_{i_-i_+}w/\|M_{i_-i_+}w\|_2$.
Conditional on $w$ and the fixed segments, $Z_1$ is standard Gaussian.
Hence $Z_1,Z_2$ are independent standard Gaussians and
\begin{equation}\label{eq:h2b}
\big|v^\top M_{i_-i_+}w\big|
=\frac{\|M_{i_-i_+}w\|_2}{\sqrt d}\,|Z_1|
\ge\frac{\mu_1\,|h_1^\top w|}{\sqrt d}\,|Z_1|
=\frac{\mu_1}{d}\,|Z_1Z_2|.
\end{equation}
Since $\sigma_1(P)\ge|a_1^{i_+\top}Pd_1^{i_-}|
=\sigma_1^{i_+}\tau_1^{i_-}|v^\top M_{i_-i_+}w|$, dividing gives, for every
pair $i_+>i_-$,
\begin{equation}\label{eq:h2c}
\frac1d\sigma_1^{i_+}\mu_1\tau_1^{i_-}
\le\sigma_1(P)\,Y_{ij},\qquad
Y_{ij}\stackrel{\mathrm{law}}=|Z_1Z_2|^{-1}.
\end{equation}
The three directions satisfy
\begin{equation}\label{eq:h2d}
\|u_i\|_{\mathrm{op}}\le\frac{\pi}{2}\,q(\mathfrak o),\qquad i=1,\dots,L,
\end{equation}
since $\|u_i\|_{\mathrm{op}}\le\|u_i\|_F\le1$ for $\mathfrak o\in\{G,A\}$ and
$\|u_i\|_{\mathrm{op}}=1/\sqrt d=q(M)$ for $\mathfrak o=M$.

\emph{Step 2 (the regions).} The scale comparison is now uniform in
the segment lengths. The residual projection still depends on which
outer segments are long. Accordingly, split the omitted pairs into
\begin{equation}\label{eq:h2e}
\mathcal A_1:=\{\{i,j\}:i,j\in\mathcal I,\ 0<|i-j|<\sqrt L\},
\qquad |\mathcal A_1|\le L^{3/2},
\end{equation}
\begin{equation}\label{eq:h2f}
\mathcal A_2:=\{\{i,j\}:|\{i,j\}\cap\mathcal I|=1,\ |i-j|\ge\sqrt L\},
\qquad |\mathcal A_2|\le (2\sqrt L+1)L,
\end{equation}
\begin{equation}\label{eq:h2g}
\mathcal A_3:=\mathcal S_{RES}^c\setminus(\mathcal A_1\cup\mathcal A_2),
\qquad |\mathcal A_3|\le5L.
\end{equation}
In $\mathcal A_1$ both outer segments have length at least $\sqrt L-1$.
In $\mathcal A_2$ the middle segment and one outer segment do.
The remaining pairs either have two boundary layers or lie within
$\sqrt L$ of each other with a boundary endpoint. This gives the
smaller count in \eqref{eq:h2g}. At least one segment has length
at least $\sqrt L$ for large $L$.

\emph{Step 3 (residual bounds by region).} Write $R=P-W^*$,
$A=\mathrm{pre}_{i_+}$, $B=\mathrm{post}_{i_-}$ and $U=u_{i_+}M_{i_-i_+}u_{i_-}$.
By \eqref{eq:h2d}, $\|U\|_{\mathrm{op}}\le(\pi/2)^2 q(\mathfrak o)^2\mu_1$.
For each long segment $H$ of length at least $\sqrt L-1$, let $H_1$ be
its leading singular term. On $\mathcal Q$,
\[
 \|H-H_1\|_*\le\sqrt{d\,t(H)}\,\|H\|_{\mathrm{op}}
 \le e^{-c d^{1/10}}\|H\|_{\mathrm{op}}.
\]
For a long $A$, nuclear norm duality gives
\[
|\langle R,(A-A_1)UB\rangle_F|
\le e^{-c d^{1/10}}\|R\|_{\mathrm{op}}\|A\|_{\mathrm{op}}\|U\|_{\mathrm{op}}\|B\|_{\mathrm{op}}.
\]
The same bound applies when replacing a long $B$ by $B_1$. By
\eqref{eq:gg1} and \eqref{eq:gg3} the residual factor with the exponential
is $o(|z^*|)$.

On $\mathcal A_1$ both endpoint
frames are aligned by Lemma~\ref{lem:galign}, so the residual projection is
$\bar z_{11}^{i_+i_-}=z^*(1+o(1))$ by \eqref{eq:g9} and the expansion
in \eqref{eq:g16}, which uses only the two outer frames. Thus
\[
|\langle R,A_1UB_1\rangle_F|
\le \|A\|_{\mathrm{op}}\|B\|_{\mathrm{op}}\|U\|_{\mathrm{op}}|\bar z_{11}^{i_+i_-}|,
\]
and
\eqref{eq:h2c}--\eqref{eq:h2d} give
\begin{equation}\label{eq:h2h}
|t^{\mathrm{RES}}_{ij}|
\le C\,q(\mathfrak o)^2\,\sigma_1(P)\,|z^*|\,Y_{ij},
\qquad \{i,j\}\in\mathcal A_1.
\end{equation}
On $\mathcal A_2$, if $i_-<\sqrt L$ then $A$ is long and
\[
 |\langle R,A_1UB\rangle_F|
 \le\|A\|_{\mathrm{op}}\|U\|_{\mathrm{op}}\|B\|_{\mathrm{op}}\|R^\top a_1^{i_+}\|_2 .
\]
For $i_+>L-\sqrt L$ use $B_1$ and $\|Rd_1^{i_-}\|_2$ instead.
Set $R_2=\max\{\|Rd^*\|_2,\|R^\top a^*\|_2\}$. By \eqref{eq:g9} both
quantities are at most $R_2+o(|z^*|)$. The Haar marginals give
\[
 \mathbb E\|W^*d^*\|_2^2=\mathbb E\|W^{*\top}a^*\|_2^2
 =\|W^*\|_F^2/d .
\]
By Markov's inequality, both norms are at most
$\sqrt{\log d/d}\,\|W^*\|_F$ with probability at least $1-2/\log d$.
Intersect this event with that of Lemma~\ref{lem:gevents}. Then \eqref{eq:g3}, \eqref{eq:teacher}
and \eqref{eq:gg3} bound $R_2/|z^*|$, and \eqref{eq:h2c} gives
\begin{equation}\label{eq:h2i}
|t^{\mathrm{RES}}_{ij}|
\le C\,q(\mathfrak o)^2\,\sigma_1(P)\,R_2\,Y_{ij},
\qquad
\frac{R_2}{|z^*|}
\le4\sqrt d\,\log^{5/2}d,
\end{equation}
Here $R_2\ge |z^*|$ absorbs the alignment error.
On $\mathcal A_3$ we use nuclear norm duality to bound the residual pairing.
$\big|\langle P-W^*,F_{i_-i_+}\rangle\big|
\le\|P-W^*\|_{\mathrm{op}}\|F_{i_-i_+}\|_*$.
At least one of the three segments $\mathrm{pre}_{i_+}$, $M_{i_-i_+}$,
$\mathrm{post}_{i_-}$ has length at least $\sqrt L$, and its nuclear norm is
$(1+o(1))$ times its top singular value by Lemma~\ref{lem:sgap} (the off-top
singular values sum to $o(\sigma_1)$); the remaining two segments enter through
their operator norms. With the operator norm bound \eqref{eq:h2d} and the scale
\eqref{eq:h2c} this gives
\begin{equation}\label{eq:h2j}
|t^{\mathrm{RES}}_{ij}|
\le C\,q(\mathfrak o)^2\,\sigma_1(P)\,\|P-W^*\|_{\mathrm{op}}\,Y_{ij},
\qquad
\frac{\|P-W^*\|_{\mathrm{op}}}{|z^*|}
\le4d\log^2d.
\end{equation}

\emph{Step 4 (the in-band denominator).} By \eqref{eq:g25} and
\eqref{eq:gcrit}, the factor two in the residual sum absorbs both
the Gauss--Newton contribution and the remainder for large $d$. Thus
\begin{equation}\label{eq:h2k}
|\mathrm{Q}_{2,\mathcal S}(\mathfrak o)|
\ge q(\mathfrak o)^2\sum_{\{i,j\}\in\mathcal S_{RES}}|W^{\mathrm{RES}}_{ij}|.
\end{equation}
By \eqref{eq:g20}, small couplings force large segment norms.
For a lower bound we can keep only such pairs. Call $\{i,j\}$ good if
\begin{equation}\label{eq:h2l}
|b_1^{i_+\top}W_{i_+}f_1|\le\sqrt{\frac{2\log d}{d}}
\qquad\text{and}\qquad
|h_1^\top W_{i_-}c_1^{i_-}|\le\sqrt{\frac{2\log d}{d}}.
\end{equation}
In the local frames each coupling has law $\mathcal N(0,1/d)$.
The absolute values survive alignment. Each pair fails with probability
at most $4/d$ by a union bound, so Markov's inequality gives
\begin{equation}\label{eq:h2m}
\mathbb P\big(\#\text{bad}>\tfrac12|\mathcal S_{RES}|\big)
\le\frac{8}{d}.
\end{equation}
For good pairs the identity \eqref{eq:g20} gives
$\sigma_1^{i_+}\mu_1\tau_1^{i_-}\ge\sigma_1(P)\,d/(3\log d)$, and with
$|\mathcal S_{RES}|\ge L^2/4$,
\begin{equation}\label{eq:h2n}
|\mathrm{Q}_{2,\mathcal S}(\mathfrak o)|
\ge c_0\,\frac{q(\mathfrak o)^2L^2}{\log d}\,
\sigma_1(P)\,|z^*|.
\end{equation}

\emph{Step 5 (the regional sums).} Applying Lemma~\ref{lem:reciprocal} with
$N=|\mathcal A_r|$ and dividing by \eqref{eq:h2n},
\begin{equation}\label{eq:h2o}
\frac{|\mathrm{Q}_{2,\mathcal A_1}^{\mathrm{RES}}(\mathfrak o)|}
{|\mathrm{Q}_{2,\mathcal S}(\mathfrak o)|}
\le\frac{C\sigma_1(P)|z^*|L^{3/2}\log^3L}
{c_0\sigma_1(P)|z^*|L^2/\log d}
=O\Big(\frac{\log d\,\log^3L}{\sqrt L}\Big),
\end{equation}
\begin{equation}\label{eq:h2p}
\frac{|\mathrm{Q}_{2,\mathcal A_2}^{\mathrm{RES}}(\mathfrak o)|}
{|\mathrm{Q}_{2,\mathcal S}(\mathfrak o)|}
\le\frac{C\sigma_1(P)\,R_2\,L^{3/2}\log^3L}
{c_0\sigma_1(P)|z^*|L^2/\log d}
=O\Big(\frac{\sqrt d\,\mathrm{polylog}(d)}{\sqrt L}\Big),
\end{equation}
\begin{equation}\label{eq:h2q}
\frac{|\mathrm{Q}_{2,\mathcal A_3}^{\mathrm{RES}}(\mathfrak o)|}
{|\mathrm{Q}_{2,\mathcal S}(\mathfrak o)|}
\le\frac{C\sigma_1(P)\|P-W^*\|_{\mathrm{op}}L\log^3L}
{c_0\sigma_1(P)|z^*|L^2/\log d}
=O\Big(\frac{d\,\mathrm{polylog}(d)}{L}\Big).
\end{equation}

\emph{Step 6 (the Gauss--Newton complement).} On $\mathcal E_3$,
$\sigma_1^i\tau_1^i\le d^{10}\sigma_1(P)$ for every $i$, so
\begin{equation}\label{eq:h2r}
|\mathrm{Q}_{2,\mathcal S^c}^{\mathrm{GN}}(\mathfrak o)|
\le\sum_{(i,j)\in\mathcal S_{GN}^c}
\frac1d\,\sigma_1^i\tau_1^i\sigma_1^j\tau_1^j
\le L^2d^{19}\sigma_1(P)^2,
\end{equation}
and dividing by \eqref{eq:h2n} using $q(\mathfrak o)^{-2}\le d$ and
$|z^*|\ge\|W^*\|_F/(2d\log^2d)$,
\begin{equation}\label{eq:h2s}
\frac{|\mathrm{Q}_{2,\mathcal S^c}^{\mathrm{GN}}(\mathfrak o)|}
{|\mathrm{Q}_{2,\mathcal S}(\mathfrak o)|}
\le\frac{2d^{21}\log^3d\,\sigma_1(P)}{c_0\|W^*\|_F}
\le e^{-cd^{6/5}}
=o(1).
\end{equation}
Intersect the event in Step~3 with the good-pair count in
\eqref{eq:h2m} and the three sum bounds from Lemma~\ref{lem:reciprocal}.
Each region grows with $L$, so a union bound gives probability
$1-o(1)$ for this intersection. It is common to all three rules.
Now \eqref{eq:h2o}--\eqref{eq:h2q} and \eqref{eq:h2s} give
\eqref{eq:h2}, since $\sqrt d/\sqrt L\lesssim d^{-3/5}$ in \eqref{eq:c1}.
\end{proof}

\begin{proof}\textbf{of Theorem~\ref{thm:fulltax}.}
Theorem~\ref{thm:uncond} ensures that $Q_W\ne0$ and $|Q_\delta|=o(|Q_W|)$.
By Theorem~\ref{thm:tax} and Lemma~\ref{lem:band}, simultaneously for all three maps,
\begin{equation}\label{eq:h4}
\mathrm Q_2(\mathfrak o)
=\mathrm Q_{2,\mathcal S}(\mathfrak o)(1+o(1))
=q(\mathfrak o)^2 Q_W(1+o(1)).
\end{equation}
Taking ratios gives \eqref{eq:fullmain}.
\end{proof}

\begin{proof}\textbf{of Corollary~\ref{cor:invariant}.}
For the linear term we sum over individual layers, with one factor of
$q$ per layer. By \eqref{eq:a7b}, $G_i=\frac{2}{d}\bar G_i$ for all $i$.
Write $\mathcal I:=[\sqrt L,L-\sqrt L]$ for the in-band layer index set and
$\mathcal I^c:=\{1,\dots,L\}\setminus\mathcal I$ ($|\mathcal I|\ge L/2$ and
$|\mathcal I^c|\le 2\sqrt L+1$). Start with the intersection in the proof of
Lemma~\ref{lem:band}, which includes the bound on $R_2$ in \eqref{eq:h2i}.

For every in-band layer $i\in\mathcal I$, Theorem~\ref{thm:arm} applied with
test vector $f=c_1^i$ in the signed expansion \eqref{eq:b3r} gives
$\mathfrak c_i(\bar u_i^{\mathfrak o})=q(\mathfrak o)(\varsigma_i+\varrho_i(\mathfrak o))$
with $|\varrho_i(\mathfrak o)|\le e_i(\mathfrak o)=O(\sqrt{\log d/d}+e^{-cd^{1/10}})$
(as in \eqref{eq:e17}), while the gradient tail
$T_i:=\bar G_i-\bar g_{11}^i b_1^ic_1^{i\top}$ satisfies
$|\langle T_i,\bar u_i^{\mathfrak o}\rangle_F|
\le\|T_i\|_F\le\sqrt{C_{\sqrt L}}\,|\bar g_{11}^i|\le e^{-cd^{1/10}}|\bar g_{11}^i|$.
Since $\bar g_{11}^i\varsigma_i=|\bar g_{11}^i|$ and $q(\mathfrak o)^{-1}\le\sqrt d$,
\begin{equation}\label{eq:h5}
\sum_{i\in\mathcal I}\langle G_i,\bar u_i^{\mathfrak o}\rangle_F
=q(\mathfrak o)\,\Lambda_1\,\Big(1+O\Big(\sqrt{\frac{\log d}{d}}\Big)\Big),
\qquad
\Lambda_1:=\frac{2}{d}\sum_{i\in\mathcal I}|\bar g_{11}^i|.
\end{equation}
To compare the boundary with this sum we first bound $\Lambda_1$
from below. On $\mathcal E_4$, submultiplicativity gives
$\sigma_1(P)\le\sigma_1^i\|W_i\|_{\mathrm{op}}\tau_1^i\le 3\sigma_1^i\tau_1^i$
for every $i$, and by Lemma~\ref{lem:zbar} $|s_{11}^i|=|z^*|(1+o(1))$ uniformly on
$\mathcal I$, so
\begin{equation}\label{eq:h6}
\Lambda_1\ge\frac{2}{d}\sum_{i\in\mathcal I}\frac{\sigma_1(P)}{3}\,|s_{11}^i|
\ge c_1\,\frac{L}{d}\,\sigma_1(P)\,|z^*|.
\end{equation}

For the boundary layers $i\in\mathcal I^c$, assume first $1\le i<\sqrt L$ (the
case $i>L-\sqrt L$ is symmetric by transposing). Since $\mathrm{pre}_i$ has
length $L-i\ge L/2$, Lemma~\ref{lem:sgap} and a union bound over
$|\mathcal I^c|\le 2\sqrt L+1$ layers give $t_\sigma^i\le e^{-L/(8d)}$ and
$\sigma_2^i/\sigma_1^i\le e^{-L/(16d)}$ for all left boundary layers (with $t_\tau$ and $\tau$ on the right) with
probability $1-6\sqrt L\,d^2e^{-L/(600d)}=1-o(1)$. Conditional on all layers
except $W_i$, in the local frames $b_1^{i\top}W_ic_1^i=Z_i/\sqrt d$ with $Z_i\sim\mathcal N(0,1)$
(using $c_1^1=d_1^1=e_1$ at $i=1$). A union bound over $|\mathcal I^c|\le 2\sqrt L+1$
gives $|Z_i|>L^{-1/2}(\log d)^{-1}$ for all $i\in\mathcal I^c$ with probability
$1-O(1/\log d)=1-o(1)$, so $|b_1^{i\top}W_ic_1^i|\ge(dL)^{-1/2}/\log d\ge d^{-2}$;
dividing the bounds in \eqref{eq:g11} then gives
$\sin\angle(a^*,a_1^i)\le 3d^2e^{-L/(16d)}\le e^{-cd^{6/5}}$.
Decomposing $\mathrm{pre}_i=\sigma_1^i a_1^i b_1^{i\top}+(\mathrm{pre}_i)_\perp$
in $\bar G_i=\mathrm{pre}_i^\top(P-W^*)\mathrm{post}_i^\top$ gives
\begin{equation}\label{eq:h7}
\bar G_i=\sigma_1^i b_1^i\big(a_1^{i\top}(P-W^*)\mathrm{post}_i^\top\big)
+(\mathrm{pre}_i)_\perp^\top(P-W^*)\mathrm{post}_i^\top.
\end{equation}
The first term has rank~$1$ and Frobenius norm (hence also nuclear norm) at most
$\sigma_1^i\tau_1^i\|(P-W^*)^\top a_1^i\|_2\le 2\sigma_1^i\tau_1^i R_2$ (using
$\|(P-W^*)^\top a^*\|_2\le R_2$ and $e^{-cd^{6/5}}\|P-W^*\|_{\mathrm{op}}=o(|z^*|)$),
while the second term has Frobenius norm at most
$\sqrt{t_\sigma^i}\,\sigma_1^i\tau_1^i\|P-W^*\|_{\mathrm{op}}
\le e^{-cd^{6/5}}\cdot 2\|W^*\|_F\,\sigma_1^i\tau_1^i=o(\sigma_1^i\tau_1^i|z^*|/\sqrt d)$
and nuclear norm at most $\sqrt d$ times its Frobenius norm. Hence
$\|\bar G_i\|_F\le 3\sigma_1^i\tau_1^i R_2$ and
$\|\bar G_i\|_*\le 3\sigma_1^i\tau_1^i R_2$, so for every rule $\mathfrak o\in\{A,M,G\}$
(using $\|\bar u_i^M\|_{\mathrm{op}}=d^{-1/2}=q(M)$ and $\|\bar u_i^{\mathfrak o}\|_F\le1\le\frac{\pi}{2}q(\mathfrak o)$
for $\mathfrak o\in\{A,G\}$),
\begin{equation}\label{eq:h8}
\big|\langle G_i,\bar u_i^{\mathfrak o}\rangle_F\big|
\le\frac{2}{d}\cdot\frac{3\pi}{2}\,q(\mathfrak o)\,\sigma_1^i\tau_1^i R_2
\le\frac{3\pi}{d}\,q(\mathfrak o)\,R_2\,\sigma_1(P)\,\sqrt d\,|Z_i|^{-1},
\end{equation}
where the last step uses $\sigma_1(P)\ge\sigma_1^i\tau_1^i|Z_i|/\sqrt d$.
With $M_1:=\sqrt L\log L$, a union bound gives
\[
\mathbb P(\max_{i\in\mathcal I^c}|Z_i|^{-1}>M_1)
\le (2\sqrt L+1)\sqrt{2/\pi}/M_1=O(1/\log L).
\]
Also $\mathbb E[|Z_i|^{-1}\mathbf 1_{|Z_i|^{-1}\le M_1}]\le 1+\int_1^{M_1}\sqrt{2/\pi}\,t^{-1}dt\le C\log M_1$,
so Markov's inequality gives
$\sum_{i\in\mathcal I^c}|Z_i|^{-1}\le C\sqrt L\log^2 L$ with probability $1-O(1/\log L)=1-o(1)$.
By a union bound the boundary spectral, coupling and truncated-sum
estimates hold together with the initial event with probability $1-o(1)$.
Summing \eqref{eq:h8} over $i\in\mathcal I^c$, dividing by \eqref{eq:h6}, and
using $R_2/|z^*|\le 4\sqrt d\log^{5/2}d$ from \eqref{eq:h2i},
\begin{equation}\label{eq:h9}
\frac{\sum_{i\in\mathcal I^c}|\langle G_i,\bar u_i^{\mathfrak o}\rangle_F|}{q(\mathfrak o)\Lambda_1}
\le C\,\frac{R_2}{|z^*|}\,\frac{\sqrt{dL}\log^2 L}{L}
=O\!\left(\frac{d\,\mathrm{polylog}(d)}{\sqrt L}\right)=o(1),
\end{equation}
since $L\gtrsim d^{11/5}$ implies $d/\sqrt L\lesssim d^{-1/10}$. Combining \eqref{eq:h5}
and \eqref{eq:h9} yields \eqref{eq:q1scale}, and dividing \eqref{eq:fullmain} by
the square of \eqref{eq:q1scale} gives \eqref{eq:qq2inv}.
\end{proof}

%% file: appendix-experiments.tex
\section{Experimental details}\label{sec:appendix-i}
\setcounter{equation}{0}
\renewcommand{\theequation}{I.\arabic{equation}}
\renewcommand{\theHequation}{I.\arabic{equation}}

\subsection{Initialization}

For Gaussian weights and an independent Gaussian teacher (entry variance
$1/d$), we evaluate the coefficients without a finite step. Let $P_j$,
$D_j$ and $B_j$ be the coefficients of degrees zero through two in
$(W_j+t u_j)\cdots(W_1+t u_1)$. Starting from $(I,0,0)$, we compute
\begin{equation}\label{eq:recurrence}
\begin{aligned}
 P_j&=W_jP_{j-1},\qquad D_j=W_jD_{j-1}+u_jP_{j-1},\\
 B_j&=W_j B_{j-1}+u_jD_{j-1},\\
 Q_1&=2\langle P_L-W^*,D_L\rangle_F/d,\qquad
 \mathrm Q_2=(\|D_L\|_F^2+2\langle P_L-W^*,B_L\rangle_F)/d .
\end{aligned}
\end{equation}
The only new mixed terms at layer $j$ are in $u_jD_{j-1}$.
This is why the full form takes only a linear number of matrix
products in $L$. It also lets us restrict the sum by changing which
earlier updates enter this term.

\begin{table}[!ht]
\centering
\caption{Width $32$, independent Gaussian teachers. Ratios are computed
within each draw before rounding. Only the first ratio uses the band.
The last two columns use \eqref{eq:matched}.}
\label{tab:lsweep}
\small
\begin{tabular}{rr r rr r rr}
\hline
 & & Band & \multicolumn{5}{c}{Full network}\\
\cline{3-3}\cline{4-8}
$L$ & Seed & $\mathrm Q_{2,\mathcal S}$ &
\multicolumn{2}{c}{$\mathrm Q_2$} & $Q_1$ & \multicolumn{2}{c}{$K$}\\
 & & $G/M$ & $G/M$ & $A/M$ & $G/M$ & $G/M$ & $A/M$\\
\hline
64 & 1320 & 31.93 & 31.93 & 13.43 & 5.584 & 1.0240 & 1.0203 \\
64 & 1321 & 31.48 & 31.47 & 12.99 & 5.499 & 1.0408 & 1.0370 \\
64 & 1322 & 16.96 & 16.08 & 7.75 & 3.792 & 1.1184 & 1.1066 \\
64 & 2064 & 31.85 & 31.69 & 12.63 & 5.450 & 1.0668 & 1.0642 \\
64 & 2065 & 35.38 & 34.81 & 13.87 & 5.036 & 1.3725 & 1.2953 \\
\hline
256 & 2256 & 32.18 & 32.21 & 13.51 & 5.626 & 1.0175 & 1.0190 \\
256 & 2257 & 32.53 & 32.56 & 13.61 & 5.419 & 1.1089 & 1.1001 \\
\hline
512 & 2512 & 32.03 & 32.03 & 13.47 & 5.652 & 1.0027 & 1.0034 \\
512 & 2513 & 32.15 & 32.17 & 13.43 & 5.643 & 1.0101 & 1.0132 \\
\hline
2048 & 5000 & 32.00 & 32.00 & 13.37 & 5.657 & 1.0000 & 1.0013 \\
2048 & 5001 & 32.00 & 32.00 & 13.23 & 5.657 & 1.0000 & 1.0012 \\
\hline
\end{tabular}
\end{table}

\paragraph{Initialization draws.}
Table~\ref{tab:lsweep} and Figures~\ref{fig:mechanism} and~\ref{fig:matched}
use the same eleven draws. Three come from the width sweep in
Figure~\ref{fig:numerics}a, with NumPy seeds $1000+10d+j$ for
$j=0,1,2$ at each width. The remaining eight come from a depth sweep
with seeds $2000+L+j$ at $L=64,256,512$ and $5000+j$ at $L=2048$,
with $j=0,1$. Each generator draws the layers in forward order and
then the teacher. The sign census uses separate seeds $5024,5025$.
We use double precision and a full square SVD for the polar factors.

\paragraph{Restricted recurrence.}
With $k=\lceil\sqrt L\rceil$, the restricted recurrence for $D_j$
adds $u_jP_{j-1}$ only for $j\in\mathcal I$. For $B_j$ the added term
at such a layer is
\[
 u_j W_{j-1}\cdots W_{j-k+1}D_{j-k}
 \quad (j-k\ge k),
\]
and is zero otherwise. Every update in $D_{j-k}$ is at least $k$
layers behind $j$, so this keeps exactly the unordered pairs in
$\mathcal S_{RES}$. We checked the recurrence by direct pair summation.

\subsection{Projections and finite-width effects}

\begin{figure}[!ht]
\centering
\includegraphics[width=\textwidth]{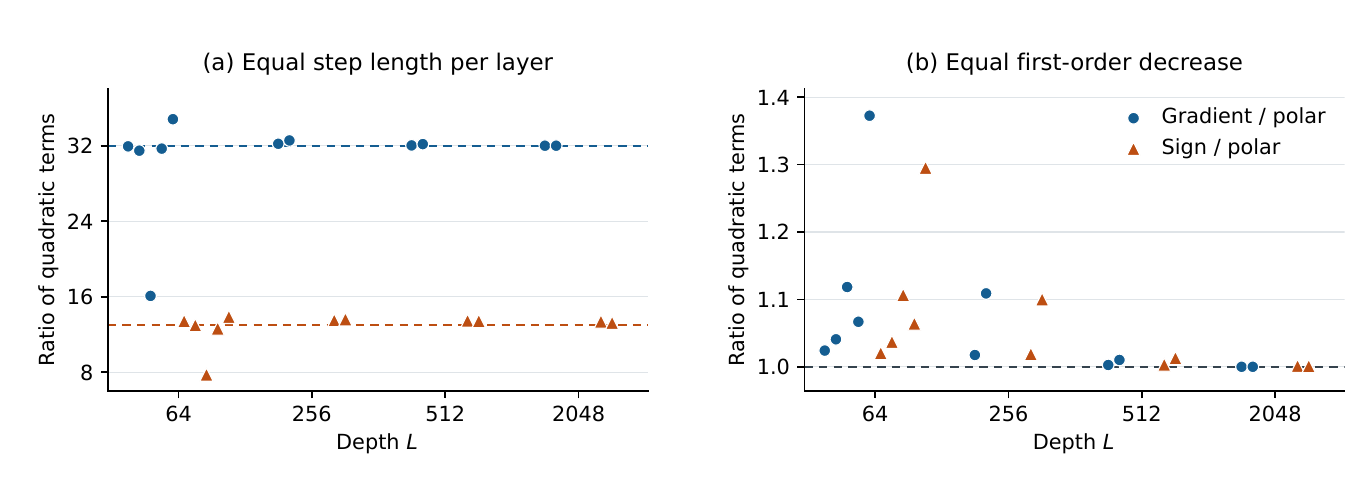}
\caption{Each point compares a gradient or sign update with a polar
update on one draw. The same draws appear in both panels, with horizontal
offsets for visibility. (a) Ratios of $\mathrm Q_2$ at equal step length.
Dashed lines mark $32$ and $4\cdot32/\pi^2$. (b) Ratios of $K$ after
matching first-order decrease. The dashed line marks equality.
Table~\ref{tab:lsweep} reports all eleven draws.}
\label{fig:matched}
\end{figure}

Figure~\ref{fig:matched} asks how much of the curvature difference
remains after matching the \emph{measured} first-order decrease on
each draw. At depth $512$ the two full gradient-to-polar ratios are
$32.03$ and $32.17$, while the ratios of $K$ differ from one by
$0.27\%$ and $1.01\%$. For sign the corresponding differences are
$0.34\%$ and $1.32\%$. At depth $64$ this normalization even reverses
which of seeds $1322$ and $2065$ is closer to prediction. The raw
ratios are $16.08$ and $34.81$, but dividing by the squares of the
measured linear ratios $3.792$ and $5.036$ gives $1.118$ and $1.373$.

\begin{figure}[!ht]
\centering
\includegraphics[width=\textwidth]{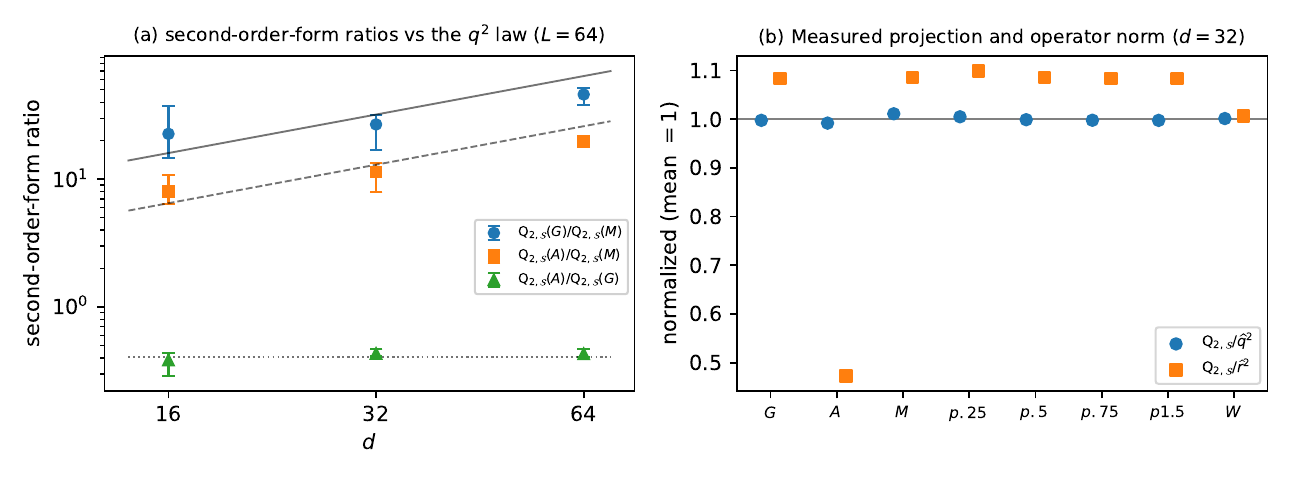}
\caption{(a) In-band ratios at depth $64$. Points show means over
three draws at each width, whiskers show ranges and lines give
the predictions in Table~\ref{tab:arms}. (b) Eight updates on one draw
at width $32$. Each series is divided by its mean over the eight
rules. $W$ is the entrywise weighted gradient.}
\label{fig:numerics}
\end{figure}

\paragraph{Variation across draws.}
The low ratio on seed $1322$ is already visible before restoring the
omitted pairs. At $d=32,L=64$ the three in-band $G/M$ ratios in
Figure~\ref{fig:numerics}a are $31.93$, $31.48$ and $16.96$ (mean $26.79$).
Restoring the omitted pairs changes the third ratio to $16.08$.
What distinguishes this draw is the concentration of the gradient.
Its leading singular mode accounts for $80.5\%$ of gradient energy
on average over interior layers, versus over $99.9\%$ on the other two.

\paragraph{Which feature of the update matters?}
To distinguish the projection onto a particular mode from the largest
stretch in any direction, we vary the update while keeping the draw
fixed. For each of the five draws at $L=64$ we add four updates that
raise the gradient singular values to powers $1/4,1/2,3/4,3/2$ and one
that multiplies gradient entries by independent weights $|Z|+0.1$,
$Z\sim\mathcal N(0,1)$. We normalize each new block to unit Frobenius
norm. We use the same masks across draws (NumPy seed $100+d+L$).

For each update let $\widehat q$ be the mean of $|(b_1^i)^\top u_i c_1^i|$
and $\widehat r$ the mean of $\|u_i\|_{\mathrm{op}}$, both over
$i\in\mathcal I$. For each feature $x$ we compute
$|\mathrm Q_{2,\mathcal S}|/x^2$ for all eight updates, then divide
its largest value by its smallest. For comparison $\widehat r_{\mathrm{all}}$
averages over all layers, as in Figure~\ref{fig:numerics}b for seed $1320$.
\begin{center}
\small
\begin{tabular}{lrrrrr}
\hline
Feature & 1320 & 1321 & 1322 & 2064 & 2065\\
\hline
Projection $\widehat q$ & 1.019 & 1.021 & 1.241 & 1.030 & 1.124\\
Operator norm $\widehat r$ & 2.307 & 2.299 & 2.140 & 2.326 & 2.057\\
Operator norm $\widehat r_{\mathrm{all}}$ & 2.323 & 2.307 & 2.040 & 2.355 & 2.002\\
\hline
\end{tabular}
\end{center}

\paragraph{Longer chains.}
At $L=2048$ the in-band and full $G/M$ ratios agree to two decimal
places on both draws. This agreement can mask a sizable change in
each coefficient. For $G$ the omitted contribution has magnitude
$15.5\%$ and $2.8\%$ of the in-band value, respectively. For sign,
the full $A/M$ ratios exceed $4d/\pi^2$ by $3.1\%$ and $2.0\%$.

To examine the mechanism behind the ratios, we evaluated \eqref{eq:o1}
on every in-band residual pair in two separate draws at $L=1024$.
For seeds $5024$ and $5025$, respectively, the fractions with sign
$\operatorname{sign}(z^*)$ were $99.3\%$ and $96.6\%$.
The respective counts were $429\,037$ and $417\,183$ out of
$431\,985$ pairs. Theorem~\ref{thm:uncond} concerns simultaneous
agreement as $d$ grows.

\subsection{Training trajectories}
\begin{figure}[!ht]
\centering
\includegraphics[width=\textwidth]{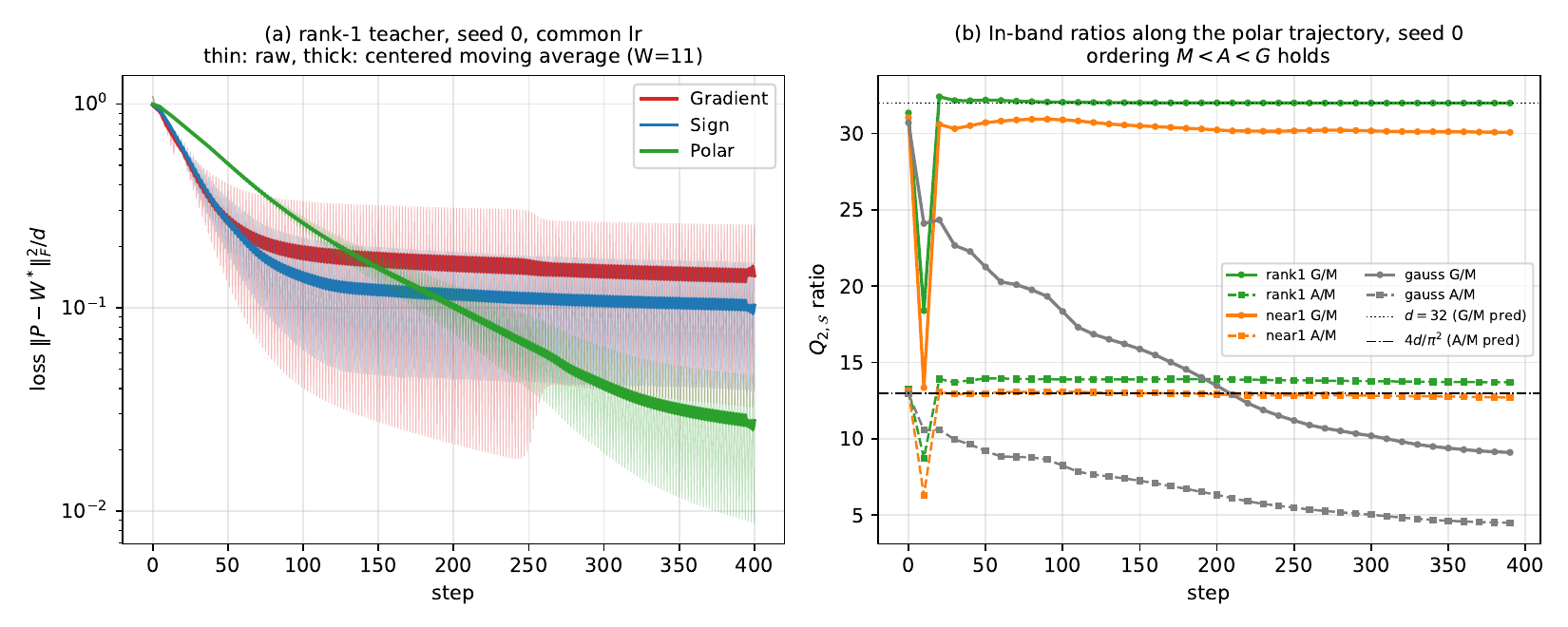}
\caption{Single-seed training trajectory ($d=32$, $L=64$, seed $0$, common
learning rate $s=0.01$).
(a) Loss on a rank-1 teacher: thin curves show raw per-step loss and thick
curves show the centered moving average ($W=11$, attenuating the period-2 step
oscillation). Despite higher early loss, the polar arm crosses below the sign and
gradient arms in late training.
(b) Ratios of the second-order form $\mathrm{Q}_{2,\mathcal S}$ of
\eqref{eq:taxs} evaluated at checkpoints along the polar trajectory for
rank-1, near-rank-1 ($\varepsilon=0.1$), and full-rank Gaussian teachers.}
\label{fig:training_ma}
\end{figure}

We train the linear chain ($d=32$, $L=64$, $5$ seeds) at a common
learning rate $s=0.01$ against
Frobenius-matched rank-1, near-rank-1 ($\varepsilon=0.1$), and full-rank
Gaussian teachers. We form the first two by retaining the leading singular
value of the Gaussian draw and multiplying the other singular values by
zero or $0.1$, respectively, before rescaling. In the training runs
and probes, the gradient rule uses
$\bar G_i/(\|\bar G_i\|_F+10^{-12})$ with $\bar G_i=dG_i/2$.
Figure~\ref{fig:training_multiseed} summarizes seeds $0$--$4$.
We report means and sample standard deviations across seeds.
Figure~\ref{fig:training_ma} gives per-step curves for seed $0$.

\paragraph{Separate trajectories.}
On the rank-one teacher the ordering of mean losses changes during
training. Over steps $40$--$60$ we find
$M:0.624\pm0.123 > A:0.378\pm0.140 > G:0.312\pm0.067$.
Over steps $351$--$400$ the order reverses on all five seeds,
with $M:0.0302\pm0.0093 < A:0.1161\pm0.0128 < G:0.1583\pm0.0137$
(Figure~\ref{fig:training_multiseed}a).

\paragraph{Directions at the same weights.}
To separate the choice of direction from the history of the weights,
we evaluate all three rules at steps $0,10,\ldots,390$ of each polar
trajectory. We take the median in-band ratios $G/M$ and $A/M$ along
each trajectory before averaging across seeds. For the rank-one
teacher the results are $31.93\pm0.14$ and $13.39\pm0.38$, close to
$d=32$ and $4d/\pi^2\approx12.97$. For the nearly rank-one teacher
they are $29.16\pm1.50$ and $12.47\pm0.69$. With a full-rank Gaussian
teacher the ratios fall to $14.54\pm2.64$ and $6.66\pm0.93$, although
$\mathrm{Q}_{2,\mathcal S}(M)<\mathrm{Q}_{2,\mathcal S}(A)<\mathrm{Q}_{2,\mathcal S}(G)$
still holds at all 40 checkpoints for each seed.

\paragraph{From a shared checkpoint to two trajectories.}
To measure actual loss decreases we now branch from weights trained
with sign or gradient updates. For each rank-one or nearly rank-one
teacher and starting rule $\mathfrak o\in\{A,G\}$ we train at
$s=0.01$ until the first $t\ge202$ such that
$|\mathcal L_{t-199}-\mathcal L_t|<0.005\max(\mathcal L_t,10^{-9})$,
or until step 8000. The rule compares the endpoints of a 200-observation
window. In the order rank-one/$A$, rank-one/$G$, near-rank-one/$A$,
near-rank-one/$G$, the counts reaching the cap were $1,5,0,4$ out of five.
We retain every checkpoint, including those at the cap.

\paragraph{Linear and quadratic contributions to the first step.}
We use the full recurrence \eqref{eq:recurrence} at the same checkpoint
for both directions. For a rule taking a step of size $h$, put
$D_1=hQ_1$, $C_2=h^2\mathrm Q_2$ and $D_2=D_1-C_2$.
Write $D$ for the actual loss decrease.
Each entry below is the mean of five ratios, with polar at $h=s$ in the
numerator and the original rule $\mathfrak o$ at
$h=s\,q(M)/q(\mathfrak o)$ in the denominator. The $C_2$ column
compares signed quadratic terms. The last column includes sample
standard deviations.
\begin{center}
\small
\begin{tabular}{llrrrr}
\hline
Teacher & Starting rule & $D_1$ & $C_2$ & $D_2$ & $D$\\
\hline
Rank-one & $A$ & 1.080 & 1.170 & 1.049 & $1.049\pm0.034$\\
Rank-one & $G$ & 1.000 & 1.002 & 1.000 & $1.000\pm0.000$\\
Nearly rank-one & $A$ & 1.045 & 1.295 & 0.990 & $0.993\pm0.007$\\
Nearly rank-one & $G$ & 1.003 & 1.755 & 0.901 & $0.894\pm0.068$\\
\hline
\end{tabular}
\end{center}
At the gradient checkpoint for seed $1$ on the nearly rank-one target,
the linear terms agree to within $0.4\%$, yet the polar quadratic term
is $3.945$ times as large. The ratio of second-order predictions is
$0.863$ and that of measured decreases is $0.862$.

The two branches then recompute their directions at their own weights,
keeping their respective learning rates fixed. For final loss the
smaller value is better, so we reverse the ratio to keep values above
one favorable to polar. After 3000 steps we divide the rescaled
branch's loss by the polar branch's loss within each seed.
For the rank-one target these ratios are $1.86\pm0.67$ from $A$ and
$0.98\pm0.06$ from $G$. For the near-rank-one target they increase to
$5.79\pm2.10$ from $A$ and $8.17\pm4.60$ from $G$.
The polar branch finishes lower in all ten near-rank-one comparisons
(Figure~\ref{fig:training_multiseed}d).

\paragraph{Paired training runs.}
For replicate $j=0,\ldots,4$, the initial chain and Gaussian teacher use
separate seeds $1000+j$ and $7000+j$. Each branch starts with a copy of
the same weights. The table gives the loss of the rescaled branch divided by
the polar loss after 3000 updates for each paired run.

\begin{center}
\small
\begin{tabular}{llrrrrr}
\hline
Teacher & Rescaled rule & Seed 0 & Seed 1 & Seed 2 & Seed 3 & Seed 4 \\
\hline
Rank-one & $A$ & 0.88 & 2.37 & 2.10 & 1.48 & 2.46 \\
Rank-one & $G$ & 1.00 & 1.03 & 1.01 & 0.87 & 0.98 \\
Near-rank-one & $A$ & 9.45 & 4.22 & 5.46 & 4.73 & 5.08 \\
Near-rank-one & $G$ & 4.95 & 14.57 & 11.54 & 4.40 & 5.38 \\
\hline
\end{tabular}
\end{center}

%% file: references.bib
@inproceedings{arora2018optimization,
  title = {On the Optimization of Deep Networks: Implicit Acceleration by Overparameterization},
  author = {Arora, Sanjeev and Cohen, Nadav and Hazan, Elad},
  booktitle = {Proceedings of the 35th International Conference on Machine Learning},
  pages = {244--253},
  year = {2018},
  editor = {Dy, Jennifer and Krause, Andreas},
  volume = {80},
  series = {Proceedings of Machine Learning Research},
  month = {10--15 Jul},
  publisher = {PMLR},
  url = {https://proceedings.mlr.press/v80/arora18a.html}
}

@inproceedings{arora2019implicit,
  author = {Arora, Sanjeev and Cohen, Nadav and Hu, Wei and Luo, Yuping},
  booktitle = {Advances in Neural Information Processing Systems},
  editor = {H. Wallach and H. Larochelle and A. Beygelzimer and F. d'Alch{\'e}-Buc and E. Fox and R. Garnett},
  publisher = {Curran Associates, Inc.},
  title = {Implicit Regularization in Deep Matrix Factorization},
  url = {https://proceedings.neurips.cc/paper_files/paper/2019/file/c0c783b5fc0d7d808f1d14a6e9c8280d-Paper.pdf},
  volume = {32},
  year = {2019}
}

@inproceedings{balles2018dissecting,
  title = {Dissecting {Adam}: The Sign, Magnitude and Variance of Stochastic Gradients},
  author = {Balles, Lukas and Hennig, Philipp},
  booktitle = {Proceedings of the 35th International Conference on Machine Learning},
  pages = {404--413},
  year = {2018},
  editor = {Dy, Jennifer and Krause, Andreas},
  volume = {80},
  series = {Proceedings of Machine Learning Research},
  month = {10--15 Jul},
  publisher = {PMLR},
  url = {https://proceedings.mlr.press/v80/balles18a.html}
}

@misc{bernstein2024old,
  author = {Jeremy Bernstein and Laker Newhouse},
  title = {Old Optimizer, New Norm: An Anthology},
  year = {2024},
  howpublished = {\href{https://arxiv.org/abs/2409.20325}{arXiv:2409.20325}},
  eprint = {2409.20325},
  archivePrefix = {arXiv}
}

@inproceedings{bernstein2025modular,
  title = {Modular Duality in Deep Learning},
  author = {Bernstein, Jeremy and Newhouse, Laker},
  booktitle = {Proceedings of the 42nd International Conference on Machine Learning},
  pages = {3920--3930},
  year = {2025},
  editor = {Singh, Aarti and Fazel, Maryam and Hsu, Daniel and Lacoste-Julien, Simon and Berkenkamp, Felix and Maharaj, Tegan and Wagstaff, Kiri and Zhu, Jerry},
  volume = {267},
  series = {Proceedings of Machine Learning Research},
  month = {13--19 Jul},
  publisher = {PMLR},
  url = {https://proceedings.mlr.press/v267/bernstein25a.html}
}

@inproceedings{bordelon2025deep,
  title = {Deep Linear Network Training Dynamics from Random Initialization: Data, Width, Depth, and Hyperparameter Transfer},
  author = {Bordelon, Blake and Pehlevan, Cengiz},
  booktitle = {Proceedings of the 42nd International Conference on Machine Learning},
  pages = {4968--4997},
  year = {2025},
  editor = {Singh, Aarti and Fazel, Maryam and Hsu, Daniel and Lacoste-Julien, Simon and Berkenkamp, Felix and Maharaj, Tegan and Wagstaff, Kiri and Zhu, Jerry},
  volume = {267},
  series = {Proceedings of Machine Learning Research},
  month = {13--19 Jul},
  publisher = {PMLR},
  url = {https://proceedings.mlr.press/v267/bordelon25a.html}
}

@misc{deng2026structure,
  author = {Shenyang Deng and Garvit Goyal and Tianyu Pang and Shuhua Yu and Yaoqing Yang},
  title = {How Does Orthogonalization Adapt to the Neural Network {Hessian} Structure? {A} Gradient Self Outer-Product Analysis at Initialization},
  year = {2026},
  howpublished = {\href{https://arxiv.org/abs/2610.28975}{arXiv:2610.28975}},
  eprint = {2610.28975},
  archivePrefix = {arXiv}
}

@misc{dragutinovic2026bias,
  author = {Sara Dragutinovi{\'c} and Yedi Zhang and Rajesh Ranganath},
  title = {To Use or not to Use {Muon}: How Simplicity Bias in Optimizers Matters},
  year = {2026},
  howpublished = {\href{https://arxiv.org/abs/2603.00742}{arXiv:2603.00742}},
  eprint = {2603.00742},
  archivePrefix = {arXiv}
}

@inproceedings{gidel2019implicit,
  author = {Gidel, Gauthier and Bach, Francis and Lacoste-Julien, Simon},
  booktitle = {Advances in Neural Information Processing Systems},
  editor = {H. Wallach and H. Larochelle and A. Beygelzimer and F. d'Alch{\'e}-Buc and E. Fox and R. Garnett},
  publisher = {Curran Associates, Inc.},
  title = {Implicit Regularization of Discrete Gradient Dynamics in Linear Neural Networks},
  url = {https://proceedings.neurips.cc/paper_files/paper/2019/file/f39ae9ff3a81f499230c4126e01f421b-Paper.pdf},
  volume = {32},
  year = {2019}
}

@article{hanin2021products,
  author = {Hanin, Boris and Paouris, Grigoris},
  title = {Non-asymptotic Results for Singular Values of {Gaussian} Matrix Products},
  journal = {Geometric and Functional Analysis},
  volume = {31},
  number = {2},
  pages = {268--324},
  year = {2021},
  doi = {10.1007/s00039-021-00560-w}
}

@misc{jordan2024muon,
  author = {Keller Jordan and Yuchen Jin and Vlado Boza and Jiacheng You and Franz Cesista and Laker Newhouse and Jeremy Bernstein},
  title = {{Muon}: An optimizer for hidden layers in neural networks},
  year = {2024},
  url = {https://kellerjordan.github.io/posts/muon/}
}

@inproceedings{kingma2015adam,
  author = {Kingma, Diederik P. and Ba, Jimmy},
  title = {{Adam}: A Method for Stochastic Optimization},
  booktitle = {3rd International Conference on Learning Representations},
  year = {2015},
  url = {https://arxiv.org/abs/1412.6980}
}

@book{ledoux2001concentration,
  author = {Ledoux, Michel},
  title = {The Concentration of Measure Phenomenon},
  series = {Mathematical Surveys and Monographs},
  volume = {89},
  publisher = {American Mathematical Society},
  year = {2001},
  doi = {10.1090/surv/089}
}

@article{newman1986distribution,
  author = {Newman, Charles M.},
  title = {The Distribution of {Lyapunov} Exponents: Exact Results for Random Matrices},
  journal = {Communications in Mathematical Physics},
  volume = {103},
  number = {1},
  pages = {121--126},
  year = {1986},
  doi = {10.1007/BF01464284}
}

@inproceedings{orvieto2022vanishing,
  title = {Vanishing Curvature in Randomly Initialized Deep {ReLU} Networks},
  author = {Orvieto, Antonio and Kohler, Jonas and Pavllo, Dario and Hofmann, Thomas and Lucchi, Aurelien},
  booktitle = {Proceedings of The 25th International Conference on Artificial Intelligence and Statistics},
  pages = {7942--7975},
  year = {2022},
  editor = {Camps-Valls, Gustau and Ruiz, Francisco J. R. and Valera, Isabel},
  volume = {151},
  series = {Proceedings of Machine Learning Research},
  month = {28--30 Mar},
  publisher = {PMLR},
  url = {https://proceedings.mlr.press/v151/orvieto22a.html}
}

@article{oseledets1968multiplicative,
  author = {Oseledets, V. I.},
  title = {A multiplicative ergodic theorem. {Lyapunov} characteristic numbers for dynamical systems},
  journal = {Transactions of the Moscow Mathematical Society},
  volume = {19},
  pages = {197--231},
  year = {1968},
  url = {https://www.mathnet.ru/eng/mmo214}
}

@inproceedings{saxe2014exact,
  author = {Saxe, Andrew M. and McClelland, James L. and Ganguli, Surya},
  title = {Exact solutions to the nonlinear dynamics of learning in deep linear neural networks},
  booktitle = {2nd International Conference on Learning Representations},
  year = {2014},
  url = {https://arxiv.org/abs/1312.6120}
}

@misc{shulgin2026quadratic,
  author = {Egor Shulgin and Sam Laing and Antonio Orvieto and Peter Richt{\'a}rik},
  title = {A Quadratic Lens on {Muon}'s Polar Update: Benefits, Pitfalls, and the Role of {Newton--Schulz}},
  year = {2026},
  howpublished = {\href{https://arxiv.org/abs/2610.30280}{arXiv:2610.30280}},
  eprint = {2610.30280},
  archivePrefix = {arXiv}
}

@inproceedings{wang2026curvature,
  author = {Wang, Shuche and Zhang, Fengzhuo and Li, Jiaxiang and Bergemann, Dirk and Yang, Zhuoran},
  title = {Why {Muon} Outperforms {Adam}: A Curvature Perspective},
  booktitle = {Advances in Neural Information Processing Systems},
  year = {2026},
  url = {https://neurips.cc/virtual/2026/poster/153556}
}

@article{wedin1972perturbation,
  author = {Wedin, Per-{\AA}ke},
  title = {Perturbation bounds in connection with singular value decomposition},
  journal = {{BIT}},
  volume = {12},
  number = {1},
  pages = {99--111},
  year = {1972},
  doi = {10.1007/BF01932678}
}

@article{weyl1912,
  author = {Weyl, Hermann},
  title = {{Das asymptotische Verteilungsgesetz der Eigenwerte linearer partieller Differentialgleichungen (mit einer Anwendung auf die Theorie der Hohlraumstrahlung)}},
  journal = {Mathematische Annalen},
  volume = {71},
  number = {4},
  pages = {441--479},
  year = {1912},
  doi = {10.1007/BF01456804}
}
